%% file: arxiv_version.tex
\documentclass{article} % For LaTeX2e
\usepackage{iclr2027_conference,times}

\input{math_commands.tex}

\usepackage{hyperref}
\usepackage{url}
\usepackage{graphicx}
\usepackage{makecell}

\newcommand{\rev}[1]{#1}
\newcommand{\projectpage}{https://baekseunghyup.github.io/PORT-website/}
\title{Self-Supervised Object-Centric Cross-View Reasoning from a Single Image}

\author{SeungHyup Baek$^{1}$, Tal Daniel$^{2}$, Chanyoung Ko$^{1}$, Junseok Kim$^{1}$, Jae Won Cho$^{1,}$\thanks{Corresponding author.} \\
$^{1}$Konkuk University \quad $^{2}$Carnegie Mellon University
}

\iclrfinalcopy % Uncomment for camera-ready version, but NOT for submission.
\begin{document}

\maketitle
\lhead{}\renewcommand{\headrulewidth}{0pt}

% \begin{center}
%     \includegraphics[width=\linewidth]{figs/teaser.pdf}
%     \captionof{figure}{
%         Your teaser figure caption.
%     }
%     \label{fig:teaser}
% \end{center}
\begin{abstract}
We introduce \textbf{Particle-based Object Representation Transport (PORT)}, a self-supervised object-centric model that directly transports object-centric latent representations extracted from a single source image to target viewpoints according to relative camera viewpoint. Rather than merely generating novel-view images, PORT transforms each object latent to predict its position, scale, compositing order, and appearance under different horizontal camera viewpoints. This enables PORT to construct viewpoint-conditioned multi-view object representations from a single image while preserving object correspondence across views, enabling downstream 3D reasoning by leveraging object latents across multiple viewpoints. We provide object-level evaluation metrics and a protocol for quantitatively assessing the accuracy of cross-view latent transport. We then demonstrate the utility of the resulting multi-view object representations in robotic manipulation and Gaussian Splatting, showing their applicability to both 3D scene representation and downstream tasks. Code and videos are available: \url{\projectpage}.

\end{abstract}

\section{Introduction}
\label{sec:Introduction}

Object-centric representations decompose a scene into a set of object-level entities that are each represented separately. This object-level decomposition captures compositional structure and has been shown to improve sample efficiency and generalization~\citep{wiedemer2024provable,zhang2026object}. Consequently, object-centric models have been successfully applied to a wide range of downstream tasks, including video prediction~\citep{daniel2024ddlp}, reinforcement learning~\citep{haramati2024entity, haramati2026hierarchical}, and imitation learning~\citep{qi2025ecdiffuser}. In robotics, representing individual objects and their states can provide a more structured basis for decision making and interaction than treating the scene as a single global representation~\citep{haramati2024entity,qi2025ecdiffuser,daniel2025lpwm}.

However, many object-centric representations are learned primarily from 2D RGB images and do not explicitly capture geometric cues such as depth and 3D spatial relationships. Such geometric information is important for downstream tasks that require reasoning and decision making in 3D environments, like robotic manipulation~\citep{shridhar2023perceiver,ze20243d}. To incorporate richer geometric information, prior work has explored 3D object-centric representations through point-cloud-based models~\citep{wang2022spaird3d}, neural rendering approaches~\citep{luo2025uocf,stelzner2021decomposing}, models that operate on explicit 3D observations such as RGB-D images or voxel grids~\citep{zhang2026ddlp}, and methods that leverage multi-view images~\citep{li2020mulmon,yuan2022ocloc}.
Yet, explicitly modeling 3D representations or processing multi-view images can increase representation complexity and computational cost, which may be undesirable for downstream settings that require efficient inference and policy learning~\citep{tian2023multi,zhang2026ddlp}.

% Hence we ask the question:
% can we instead enrich object-centric representations with richer geometric information from a single RGB image, without relying on explicit 3D representations or multi-view images at inference time?
\rev{Hence we ask the question: can we instead perform object-centric 3D reasoning from a single RGB image, without relying on explicit 3D representations or multi-view images at inference time?}
In human visual reasoning, humans can anticipate how positions and spatial configuration of objects would change under a different viewpoint~\citep{pinker1980emergent}, and this ability is consistent with humans forming and manipulating internal representations that preserve 3D spatial relationships~\citep{pinker1980mental}. 
% Inspired by this capability, we hypothesize that learning to predict how object states—including position, scale, compositing order, and visibility—transform under changes in camera viewpoint, while preserving object correspondence across views, can equip 2D object-centric representations with 3D-relevant geometric structure.
\rev{Inspired by this capability, we hypothesize that a multi-view objective can encourage the learned representation space to capture geometric cues for 3D reasoning by training the model to predict how the same object’s attributes change with viewpoint.}

In this work, we introduce \textbf{Particle-based Object Representation Transport (PORT)}, a self-supervised object-centric model for reasoning about object states across camera viewpoints from a single image. Given a viewpoint change, PORT directly transforms each object's latent representation to predict its position, scale, compositing order, visibility, and appearance at the target viewpoint. By maintaining source-object correspondence throughout this transformation, PORT constructs viewpoint-conditioned object-centric multi-view representations from a single image.
It builds on the efficient particle-based object-centric representation introduced by
~\cite{daniel2025lpwm}.
Existing evaluations of object-centric representations primarily focus on reconstruction quality or the quality of latents independently inferred at each viewpoint, making it difficult to assess how accurately a source object latent is transformed into a state at the target viewpoint corresponding to the same physical object. To address this, we introduce a dataset construction and evaluation protocol, together with object-centric metrics that measure how accurately object position and scale are predicted at target viewpoints while preserving source-object correspondence. 
% We further compare 3D coordinates recovered from object locations predicted across multiple viewpoints with the ground truth to assess how well the learned representation reflects the underlying 3D geometry.
\rev{We further evaluate how accurately 3D object positions and depths can be estimated from object states predicted across viewpoints.}
Finally, we apply PORT to downstream tasks such as robotic manipulation and Gaussian Splatting~\citep{kerbl20233d} to evaluate whether the learned object-centric multi-view representation provides useful information for downstream tasks.

Our contributions are summarized as follows: (1) We propose PORT, a self-supervised object-centric model that generates viewpoint-conditioned multi-view representations from a single RGB image via camera-conditioned object transport; 
% (2) We show that the learned representations capture 3D geometric information and introduce an object-centric dataset construction and evaluation protocol for measuring cross-view geometric consistency; 
\rev{We show that the learned representation space captures 3D geometric information and introduce an object-centric dataset construction and evaluation protocol for measuring cross-view geometric consistency; }
and (3) We demonstrate the utility of transported representations for downstream tasks, including Gaussian Splatting and robotic manipulation, without requiring additional multi-view or explicit 3D observations at inference time.

%------Related Work---------
\section{Related Work}
\label{sec:Related Work}
Our work learns to transform object-centric representations across camera viewpoints from a single image, using novel-view reconstruction as a self-supervised training signal. In the following, we review related works in self-supervised object-centric learning, multi-view and 3D object-centric representation learning, and single-image novel view synthesis.

\textbf{Self-Supervised Object-Centric Representation Learning.}
Self-supervised object-centric learning aims to decompose visual scenes into latent entities corresponding to individual objects without object-level supervision. Existing approaches can be broadly categorized as follows:
% into patch-based, slot-based, and particle-based methods. 
\textbf{Patch-based approaches} ~\citep{lin2020space,crawford2019spair,stanic2019rsqair} infer object latents from local image regions; 
\textbf{Slot-based approaches}~\citep{locatello2020slotattn,burgess2019monet,engelcke2019genesis,greff2019iodine}
\rev{assign visual information to a predefined set of latent slots through attention, with recent work mitigating random slot initialization and fixed slot counts via clustering~\citep{Gao_2023_BMVC}; }
\textbf{Particle-based approaches}~\citep{daniel22adlp,daniel2024ddlp,daniel2025lpwm} represent objects using learned keypoint-centered latent particles. In particular, particle-based representations provide compact and interpretable object representations in which spatial and appearance-related properties are explicitly parameterized as separate attributes. DLP~\citep{daniel22adlp} introduced particles that separate object position from appearance, with subsequent variants incorporating additional attributes such as scale, compositing order, and presence. This explicit attribute-wise representation is particularly suitable for our setting, where geometric object states must be transformed according to changes in camera viewpoint. DDLP~\citep{daniel2024ddlp} extended particle representations to object-centric video prediction, and LPWM~\citep{daniel2025lpwm} further developed them into a self-supervised object-centric world model with richer particle attributes and temporal dynamics. Our work builds on the DLPv3 representation introduced in LPWM, focusing on how object states transform under changes in camera viewpoint.

\textbf{Object-Centric Multi-View and 3D Representation Learning.}
Prior work has extended object-centric representations to 3D through several directions. Object-centric neural rendering approaches construct object-level neural fields or radiance representations and render them from novel viewpoints~\citep{yu2021unsupervised,qi2023slot,stelzner2021decomposing,luo2025uocf,liu2024slotlifter}, while multi-view representation learning methods leverage observations from multiple viewpoints to learn viewpoint-consistent object representations~\citep{sajjadi2022object,tian2023multi,wang2026ocra}. Other approaches obtain object-level 3D representations by directly
using explicit 3D observations such as RGB-D images or voxel
grids~\citep{wang2022spaird3d,zhang2026ddlp}, or by decoding latent
particles into 3D Gaussians, as demonstrated by
ParticleSplat~\citep{He_2027_WACV}.
These approaches obtain richer object-level geometry by constructing implicit or explicit 3D representations, or by leveraging observations from multiple viewpoints. Consequently, an object's state at a novel viewpoint is typically derived through an intermediate 3D representation or from multi-view information, making the resulting geometry dependent on the quality of that representation or the availability of additional observations. Rather than requiring a complete 3D reconstruction or additional observations at inference time, we directly learn how the geometric state of each source object transforms as a function of the target camera condition.

\textbf{Novel View Synthesis from a Single Image.}
Recent single-image novel view synthesis methods leverage strong priors from large pre-trained generative models to synthesize target views conditioned on relative camera pose, with subsequent work extending this paradigm to full-scene generation and improved multi-view consistency~\citep{liu2023zero,zeronvs,seo2024genwarp,liu2024syncdreamer,gao2024cat3d}. Among these methods, MOVIS~\citep{lu2025movis} particularly addresses object placement and cross-view inconsistency in compositional multi-object scenes by incorporating depth and object-mask cues. These methods primarily focus on generating high-quality target-view images through diffusion-based generation rather than learning their internal latent representations as persistent object-level representations. In contrast, our goal is to learn at the representation level how the state of the same object changes under camera viewpoint transformations. 
% is not visual fidelity itself,
% but to learn at the representation level how the state of the same object changes under camera viewpoint transformations. 
% To this end, we maintain each source object as a persistent entity across viewpoints. 
% These camera-conditioned object transformations are learned without explicit geometric supervision, using novel-view reconstruction as a self-supervised training signal.
To this end, we maintain each source object as a persistent entity and transform its state across viewpoints conditioned on the relative camera pose. This transformation is learned without explicit geometric supervision, using novel-view reconstruction as a self-supervised training signal.
% \vspace{-5mm}

%method --------------------------------------

\section{Background}
\label{sec:background}
% \vspace{-0.5em}
\textbf{Deep Latent Particles (DLP).}
DLP~\citep{daniel22adlp,daniel2024ddlp} is a self-supervised object-centric model formulated as a variational autoencoder (VAE~\cite{kingma2014autoencoding}), where the latent space is structured as a set of particles representing localized entities in an image. Given an RGB image $I \in \mathbb{R}^{3 \times H \times W}$, DLP encodes it into $M$ foreground particles $\{z_{\mathrm{fg}}^m\}_{m=1}^{M}$ and a single background latent $z_{\mathrm{bg}}$. Following the latest DLP formulation, DLPv3~\citep{daniel2025lpwm}, each foreground particle is represented by a set of disentangled stochastic attributes $z_{\mathrm{fg}} = [z_p, z_s, z_d, z_t, z_f] \in \mathbb{R}^{6+d_{\mathrm{obj}}}$. Here, $z_p \in \mathbb{R}^{2}$ with $z_p \sim \mathcal{N}(\mu_p,\sigma_p^2)$ denotes the image-plane position; $z_s \in \mathbb{R}^{2}$ with $z_s \sim \mathcal{N}(\mu_s,\sigma_s^2)$ denotes the spatial scale; $z_d \in \mathbb{R}$ with $z_d \sim \mathcal{N}(\mu_d,\sigma_d^2)$ denotes the depth ordering that specifies the \rev{compositing order;} $z_t \in [0,1]$ with $z_t \sim \mathrm{Beta}(a,b)$ denotes the transparency that controls particle visibility; and $z_f \in \mathbb{R}^{d_{\mathrm{obj}}}$ with $z_f \sim \mathcal{N}(\mu_f,\sigma_f^2)$ denotes the appearance feature. The background is represented by a separate latent $z_{\mathrm{bg}} \in \mathbb{R}^{d_{\mathrm{bg}}}$ with $z_{\mathrm{bg}} \sim \mathcal{N}(\mu_{\mathrm{bg}},\sigma_{\mathrm{bg}}^2)$, which captures global background appearance.
The decoder generates a spatial appearance map and a corresponding alpha-channel mask for each foreground particle, which are composited according to the particle position, scale, compositing order, and transparency to reconstruct the input image. These particle-wise alpha masks provide a pixel-space decomposition of foreground entities and background. The entire DLP model is trained without object-level supervision by optimizing the evidence lower bound (ELBO).

\begin{figure*}[t]
\centering
\includegraphics[width=\linewidth]{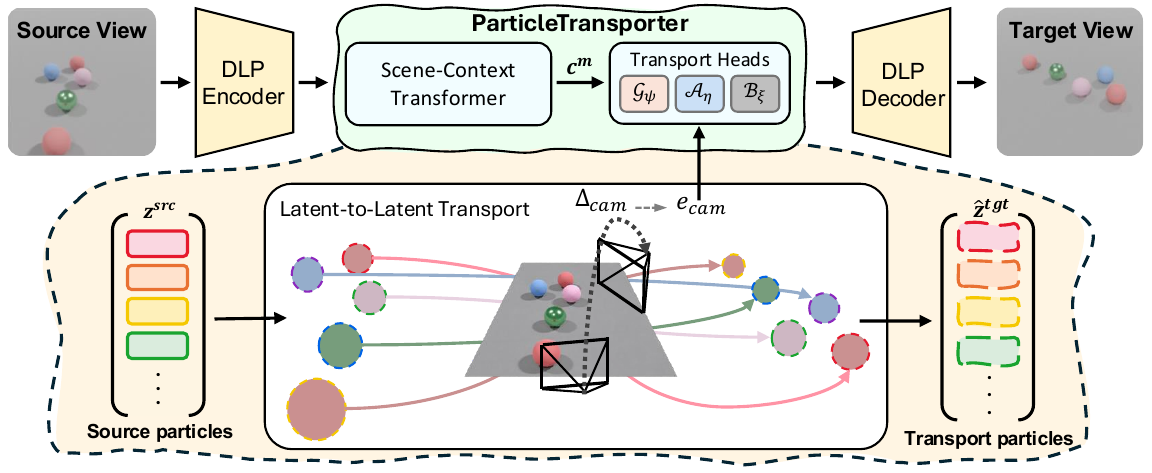}
% \vspace{-0.5cm}
\caption{
\textbf{Overview of PORT.}
Source-view object-centric latents extracted by the DLP encoder are directly transported to their corresponding target-view latent states conditioned on the relative camera change $\Delta_{\mathrm{cam}}$, while preserving cross-view object correspondence. The transported latents are then rendered by the same DLP decoder to reconstruct the target view. The bottom illustration depicts the latent-to-latent transport from source-view object latents to their target-view states.
}
\label{fig:main_figure}
% \vspace{-3mm}
\end{figure*}

\section{Particle-based Object Representation Transport (PORT)}
\label{sec:method}
% \vspace{-2mm}

Our goal is to directly transport source-view object-centric latents into
their corresponding target-view latents, given a source RGB image
$I^{\mathrm{src}} \in \mathbb{R}^{3 \times H \times W}$ and \rev{a camera feature
$e_{\mathrm{cam}}$ encoding the relative camera transformation from the
source to the target viewpoint.}
% This is not straightforward: 
As DLP outputs an \textit{unordered set of particles},
so particle $m$ encoded from view A does not necessarily represent the same
object as particle $m$ encoded from view B, and no ground-truth correspondence
is available during training. 
So, rather than inferring a target-view representation
and matching it to the source, we propose \textbf{Particle-based Object Representation Transport (PORT)} that 
transports each source particle to its
target-view state while retaining its index, so that object-level correspondence
is preserved by construction.

% PORT builds on the standard DLP encoder $E_{\phi}$ and decoder $D_{\theta}$, and introduces a camera-conditioned \textbf{ParticleTransporter} for transporting source-view object latents to a target viewpoint. The overall pipeline is illustrated in Figure~\ref{fig:main_figure}.
\rev{We jointly train the standard DLP encoder $E_{\phi}$, decoder $D_{\theta}$, and a camera-conditioned \textbf{ParticleTransporter} end to end, where the ParticleTransporter transports source-view object latents to a target viewpoint.} The overall pipeline is illustrated in Figure~\ref{fig:main_figure}.
Given a source image, the encoder infers the source-view foreground latents
$Z_{\mathrm{fg}}^{\mathrm{src}}=\{z_{\mathrm{fg}}^m\}_{m=1}^{M}$
together with a source background latent $z_{\mathrm{bg}}^{\mathrm{src}}$.
These source latents are decoded to reconstruct the source view, while
ParticleTransporter transforms them according to the relative viewpoint change,
producing the target-view latents
$\hat Z_{\mathrm{fg}}^{\mathrm{tgt}}=\{\hat z_{\mathrm{fg}}^m\}_{m=1}^{M}$
and $\hat z_{\mathrm{bg}}^{\mathrm{tgt}}$.
The transported target-view latents are then rendered by the same decoder to
reconstruct the corresponding target view.

\subsection{ParticleTransporter}
\label{sec:cross_view_transport}

\textbf{ParticleTransporter} directly transports each source foreground particle to the target viewpoint while preserving its cross-view correspondence, and transforms the background latent accordingly. In this process, the particle position, scale, compositing order, transparency, and appearance are transformed into their target-view states.
\rev{In our main experiments, we condition transport on the relative azimuth
$\Delta_{\mathrm{cam}} \in (-\pi, \pi]$, encoded as
$e_{\mathrm{cam}} =
[\Delta_{\mathrm{cam}}, \sin\Delta_{\mathrm{cam}}, \cos\Delta_{\mathrm{cam}}]$.\footnote{\rev{Appendix~\ref{app:camera_conditioning}
reports additional results for two camera encodings: one using relative
azimuth and elevation, and one using a relative $\mathrm{SE}(3)$
transformation.}}}
ParticleTransporter consists of a Scene-Context Transformer and three
camera-conditioned transport branches: Geometry and Visibility
($\mathcal{G}_{\psi}$), Appearance ($\mathcal{A}_{\eta}$), and Background
($\mathcal{B}_{\xi}$).

% \textbf{Scene-Context Transformer:}
% To transform each object representation appropriately under a change in camera viewpoint, it is important to consider not only the state of the individual particle but also its relative spatial arrangement with other objects in the scene. As the viewpoint changes, object position, scale, depth ordering, and visibility \td{you can just write "objects' attributes can change..."} can change jointly with respect to surrounding objects. To incorporate this scene-level relational information, the Scene-Context Transformer constructs a contextual representation from the full set of source particles for geometric and visibility transport. Specifically, the position $z_p^m$, scale $z_s^m$, depth $z_d^m$, and appearance feature $z_f^m$ of each foreground particle are concatenated and processed by a Transformer encoder:
% \[
% \{c^m\}_{m=1}^{M}
% =
% \operatorname{TransformerEnc}
% \left(
% \{u^m\}_{m=1}^{M}
% \right),
% \qquad
% u^m =
% [z_p^m, z_s^m, z_d^m, z_f^m].
% \]
% Through self-attention, the resulting contextual representation $c^m$ incorporates information from the other source particles and is used to predict the geometric transformation and visibility of particle $m$ under the target viewpoint.
\textbf{Scene-Context Transformer:}
Under a change in camera viewpoint, objects' attributes do not change in
isolation; how each object transforms depends on its spatial arrangement
relative to the other objects in the scene.
To incorporate this scene-level
relational information, the Scene-Context Transformer constructs a contextual
representation from the full set of source particles, which is used for
geometric and visibility transport. Specifically, the position $z_p^m$, scale
$z_s^m$, compositing order $z_d^m$, and appearance feature $z_f^m$ of each foreground
particle are concatenated and processed by a Transformer encoder:
\[
\{c^m\}_{m=1}^{M}
=
\operatorname{TransformerEnc}
\left(
\{u^m\}_{m=1}^{M}
\right),
\qquad
u^m =
[z_p^m, z_s^m, z_d^m, z_f^m].
\]

\textbf{Geometric Attribute and Visibility Transport ($\mathcal{G}_{\psi}$):}
Position $z_p^m$, scale $z_s^m$, and \rev{compositing order} $z_d^m$
can change jointly with the camera viewpoint. We therefore group them as
\emph{geometric attributes} and jointly predict their target-view
transformations using a shared geometry network. Specifically, the geometry
network takes the source geometric attributes, camera feature
$e_{\mathrm{cam}}$, and scene-context feature $c^m$, and predicts residual
changes $\Delta z_p^m, \Delta z_s^m, \Delta z_d^m$ for each attribute together
with a visibility logit $g^m$:
\[
\begin{gathered}
(\Delta z_p^m,\, \Delta z_s^m,\, \Delta z_d^m,\, g^m)
= \mathcal{G}_{\psi}\!\left(
[z_p^m,\, z_s^m,\, z_d^m,\, e_{\mathrm{cam}},\, c^m]
\right), \\
(\hat z_p^m,\, \hat z_s^m,\, \hat z_d^m,\, \hat z_t^m)
=
(z_p^m+\Delta z_p^m,\,
 z_s^m+\Delta z_s^m,\,
 z_d^m+\Delta z_d^m,\,
 z_t^m\sigma(g^m)).
\end{gathered}
\]
Here, $\mathcal{G}_{\psi}$ consists of a shared MLP followed by
attribute-specific linear prediction heads. The sigmoid function
$\sigma(\cdot)$ converts the visibility logit $g^m \in \mathbb{R}$ into a soft
visibility gate $\sigma(g^m) \in (0,1)$, which modulates the contribution of
particle $m$ to the target-view rendering.

\textbf{Appearance Transport ($\mathcal{A}_{\eta}$):}
For appearance transport, ParticleTransporter predicts the target appearance $\hat z_f^m$ from the source appearance $z_f^m$, source and transported positions $(z_p^m, \hat z_p^m)$, and camera feature $e_{\mathrm{cam}}$, without directly using the scene-context feature $c^m$. This avoids directly mixing appearance information across particles while allowing the appearance transformation to depend on the particle's predicted geometric displacement. Even under the same viewpoint change, different particles can undergo different image-plane displacements depending on their source positions, leading to different view-dependent appearance changes:
\[
\Delta z_f^m
=
\mathcal{A}_{\eta}\!\left([z_p^m,\, \hat z_p^m,\, z_f^m,\, e_{\mathrm{cam}}]\right),
\qquad
\hat z_f^m = z_f^m + \Delta z_f^m.
\]

\textbf{Background Transport ($\mathcal{B}_{\xi}$):}
Background transport independently transforms the source background latent
$z_{\mathrm{bg}}$ into its target-view state $\hat z_{\mathrm{bg}}$,
conditioned on $e_{\mathrm{cam}}$:
\[
\Delta z_{\mathrm{bg}}
=
\mathcal{B}_{\xi}\!\left([z_{\mathrm{bg}},\, e_{\mathrm{cam}}]\right),
\qquad
\hat z_{\mathrm{bg}} = z_{\mathrm{bg}} + \Delta z_{\mathrm{bg}}.
\]
This allows the model to capture viewpoint-dependent changes in global
background appearance independently of the foreground particles. We use the
same decoder $D_{\theta}$ to render both the source and transported particle
representations. The encoded source particles are decoded to reconstruct the
source image, while the transported foreground particles and background latent
are decoded to reconstruct the corresponding target view, thereby avoiding
explicit matching in the latent space. Using the same decoder encourages the
transported particles to preserve the same latent structure and semantics as
the source particles.

\subsection{Optimization and Training}
\label{sec:training}

During training, we assume access to a dataset of multi-view scenes, where
each scene is observed from multiple viewpoints with known relative camera
azimuths. During inference, PORT requires only a single source image. Given
such a dataset, the entire model is trained end-to-end, optimizing the encoder,
ParticleTransporter, and decoder jointly. For the source view, we maintain the
original ELBO objective of DLP~\citep{daniel2025lpwm}, consisting of a
reconstruction term and a KL-divergence term. Specifically, we minimize a
reconstruction loss $\mathcal{L}_{\mathrm{rec}}^{src}$ between $I^{src}$ and
its reconstruction $\hat I^{src}$, 
and regularize the source-view latent posterior toward the DLP prior using
the KL-divergence objective $\mathcal{L}_{\mathrm{KL}}$.

We construct a set of transported reconstruction targets that includes the
source view itself with $\Delta_{\mathrm{cam}}=0$ together with the available
target views. Let $N$ denote the number of transported reconstruction targets,
including the identity target. We define the transported target-view
reconstruction loss as
\[
\mathcal{L}_{\mathrm{rec}}^{tgt}
=
\frac{1}{N}
\sum_{j=1}^{N}
\ell_{\mathrm{rec}}
\left(
I_j^{tgt}, \hat I_j^{tgt}
\right),
\]
where $\ell_{\mathrm{rec}}$ denotes the image reconstruction loss. Including
the identity target encourages ParticleTransporter to preserve the source
representation when no viewpoint change is applied.

Finally, we apply a transport Chamfer loss $\mathcal{L}_{\mathrm{TC}}$ to
align the unordered sets of transported and target-view particles without
requiring costly explicit one-to-one matching. For this loss, the target images
are encoded by the same encoder under stop-gradient, such that the inferred
target particles are used only as reference particles for transport alignment.
We provide the mathematical definition of the Chamfer-distance regularization
in Appendix~\ref{app:Loss}.

The final training objective is
\[
\mathcal{L}
=
\lambda_{\mathrm{rec}}
\left(
\mathcal{L}_{\mathrm{rec}}^{src}
+
\mathcal{L}_{\mathrm{rec}}^{tgt}
\right)
+
\lambda_{\mathrm{KL}}\mathcal{L}_{\mathrm{KL}}
+
\lambda_{\mathrm{TC}}\mathcal{L}_{\mathrm{TC}}.
\]
We implement PORT in PyTorch~\citep{paszke2019pytorch} and optimize all
components end-to-end using Adam~\citep{adam_14} with a learning rate of
$8\times10^{-5}$. Full loss formulations, dataset-specific loss weights,
training schedules, optimization settings and additional hyperparameters are provided in Appendix~\ref{app:Loss}.

\section{Experiments}
\label{sec:Experiments}

We first describe the datasets and object-centric evaluation protocol used throughout our experiments (Sec.~\ref{datasets_metrics}). We then evaluate
(i) how accurately our model transports individual object states across viewpoints (Sec.~\ref{cross_view}), 
% (ii) the extent to which its learned 2D object-centric representation captures 3D geometric structure (Sec.~\ref{3d_geometry})
\rev{(ii) how well its cross-view object predictions support 3D position and depth estimation (Sec.~\ref{3d_geometry})},
(iii) the utility of 
% this representation
\rev{the transported representations}
for
downstream tasks (Sec.~\ref{downstream}), and (iv) key design choices of PORT through ablation studies (Appendix~\ref{app:ablation}).

\subsection{Datasets and Evaluation Metrics}
\label{datasets_metrics}
% Most prior novel-view synthesis methods operate primarily in pixel space and do not explicitly model object-level position, scale, or persistent identity across views. To this end, we design our evaluation datasets and protocol to directly assess these object-centric capabilities.

\textbf{Datasets:} 
To enable direct evaluation of cross-view object-centric transport, we develop
a dataset generation protocol that provides consistent object-level annotations
across viewpoints solely for evaluation and use it to construct two datasets:
\textbf{TP-OBJ3D} and \textbf{TP-GROCERY}. TP-OBJ3D extends the setting of
OBJ3D~\citep{lin2020improving} to a multi-view setup rendered with
Kubric~\citep{greff2022kubric}, providing persistent object identities and
geometric annotations across views. To evaluate transport beyond simple
primitive shapes, we further construct TP-GROCERY using the same generation
protocol with more realistic everyday object geometry, drawing assets from
ShapeNetV2~\citep{chang2015shapenet} and the YCB Object
Set~\citep{calli2015ycb}. We additionally use
CLEVR3D~\citep{stelzner2021decomposing} as an external benchmark to evaluate
generalization in a distinct object-centric scene setting. Finally, we use
PandaPush~\citep{haramati2024entity,makoviychuk2021isaac} to evaluate the
downstream utility of the learned representation for robotic manipulation.
Detailed dataset descriptions and the generation protocol are provided in
Appendix~\ref{app:datasets}.

\textbf{Metrics:}
To evaluate whether object representations are correctly transported across viewpoints, we introduce three object-level metrics. \textbf{Position Error} measures the distance between predicted and ground-truth object locations in the target view, reported in pixels. \textbf{Scale Error} measures the discrepancy between predicted and ground-truth source-to-target changes in object extent using bounding-box width and height and is reported as a multiplicative deviation (\%). \textbf{Identity Accuracy} measures the fraction of object representations that remain associated with the same physical object across viewpoints. Since our model also generates target-view images, we additionally report PSNR, SSIM, and LPIPS. To further evaluate 3D geometric consistency, we triangulate the transported 2D object locations across multiple viewpoints and measure the distance between the estimated 3D position and the ground-truth object center. Further details are provided in Appendix~\ref{app:metrics}.
% Detailed metric definitions, matching procedures, and the triangulation protocol are provided in Appendix~\ref{app:metrics}.

\subsection{Cross-View Object-Centric Transport}
\label{cross_view}
\begin{table}[t]
\centering
\small
\setlength{\tabcolsep}{5pt}
\begin{tabular}{llccc}
\toprule
Dataset & Method
& Pos. [px] (S/U/A) $\downarrow$
& Scale [\%] (S/U/A) $\downarrow$
& Identity Acc. (S/U/A) $\uparrow$ \\
\midrule

\multirow{3}{*}{TP-OBJ3D}
& LPWM (Oracle)
& 3.8 / 5.4 / 5.4
& \textbf{19.3} / 19.7 / 18.0
& -- \\

& LPWM (Tracked)
& 39.7 / 39.9 / 39.9
& 33.0 / 32.9 / 32.2
& 0.276 / 0.292 / 0.292 \\

& \textbf{PORT}
& \textbf{2.3 / 2.6 / 2.6}
& 21.9 / \textbf{18.1 / 15.9}
& \textbf{0.998 / 0.998 / 0.998} \\

\midrule

\multirow{3}{*}{TP-GROCERY}
& LPWM (Oracle)
& 3.7 / 3.7 / 3.7
& 15.8 / 15.9 / 15.9
& -- \\

& LPWM (Tracked)
& 35.4 / 35.5 / 35.5
& 41.9 / 42.5 / 42.3
& 0.306 / 0.304 / 0.305 \\

& \textbf{PORT}
& \textbf{3.5 / 3.5 / 3.5}
& \textbf{10.9 / 10.9 / 10.9}
& \textbf{0.995 / 0.995 / 0.995} \\

\midrule

\multirow{4}{*}{CLEVR3D}
& LPWM (Oracle)
& 9.8 / 13.3 / 13.3
& \textbf{16.5 / 21.8} / 23.3
& -- \\

& LPWM (Tracked)
& 37.4 / 38.5 / 38.5
& 73.3 / 64.1 / 60.8
& 0.375 / 0.305 / 0.305 \\

& OSRT (Tracked)
& 6.5 / 44.6 / 44.3
& 20.0 / 53.2 / 35.5
& 0.989 / 0.392 / 0.397 \\

& \textbf{PORT}
& \textbf{6.1 / 7.3 / 7.3}
& 23.1 / 21.9 / \textbf{19.8}
& \textbf{0.997 / 0.996 / 0.996} \\

\bottomrule
\end{tabular}

\caption{
Cross-view object representation results.
S/U/A refer to results on Seen, Unseen, and All evaluation viewpoints, respectively.
Seen corresponds to source-to-target relative azimuths used during training,
and Unseen corresponds to intermediate relative azimuths sampled only during evaluation.
See Appendix~\ref{app:metrics} for dataset-specific sweep intervals.
All evaluations use held-out scenes.
Position error is reported in pixels, scale error in percent, and identity accuracy as a fraction.
Oracle independently matches predicted representations to ground-truth objects at each target view,
whereas Tracked retains the source-view assignments across viewpoints.
}
\label{tab:cross_view_transport}
% \vspace{-1mm}
\end{table}

\begin{table*}[t]
\centering
\footnotesize
\setlength{\tabcolsep}{3.5pt}
\renewcommand{\arraystretch}{1.05}

\begin{tabular}{@{}llccclccc@{}}
\toprule
& \multicolumn{4}{c}{\textbf{Novel-View Reconstruction}}
& \multicolumn{4}{c}{\textbf{3D Triangulation}} \\
\cmidrule(lr){2-5}
\cmidrule(l){6-9}

\textbf{Dataset}
& \textbf{Method}
& PSNR $\uparrow$
& SSIM $\uparrow$
& LPIPS $\downarrow$
& \textbf{Method}
& $E_{\mathrm{3D}}$ $\downarrow$
& $E_{xy}$ $\downarrow$
& $z$ Bias \\
\midrule

\multirow{3}{*}{TP-OBJ3D}
& Zero-1-to-3
& \textbf{38.49} & 0.976 & 0.092
& LPWM (Oracle)
& 0.262 & 0.097 & $-0.227$ \\

& LPWM
& 35.66 & 0.967 & 0.028
& LPWM (Tracked)
& 2.724 & 2.461 & $-0.410$ \\

& \textbf{PORT}
& 37.50 & 0.976 & \textbf{0.024}
& \textbf{PORT}
& \textbf{0.163} & \textbf{0.045} & $-0.153$ \\

\midrule

\multirow{3}{*}{TP-GROCERY}
& Zero-1-to-3
& \textbf{32.21} & \textbf{0.945} & 0.119
& LPWM (Oracle)
& \textbf{0.232} & 0.126 & $-0.131$ \\

& LPWM
& 29.81 & 0.924 & \textbf{0.079}
& LPWM (Tracked)
& 2.395 & 2.204 & $-0.172$ \\

& \textbf{PORT}
& 30.16 & 0.922 & 0.086
& \textbf{PORT}
& 0.248 & \textbf{0.116} & $-0.165$ \\

\midrule

\multirow{4}{*}{CLEVR3D}
& Zero-1-to-3
& \textbf{35.89} & \textbf{0.964} & \textbf{0.040}
& OSRT (Tracked)
& 0.449 & 0.329 & $-0.272$ \\   

& LPWM
& 28.72 & 0.907 & 0.083
& LPWM (Oracle)
& 0.646 & 0.452 & $-0.369$ \\

& OSRT
& 32.90 & 0.941 & 0.295
& LPWM (Tracked)
& 2.565 & 2.475 & $-0.049$ \\

& \textbf{PORT}
& 28.60 & 0.901 & 0.088
& \textbf{PORT}
& \textbf{0.401} & \textbf{0.085} & $-0.387$ \\

\bottomrule
\end{tabular}

\caption{
Novel-view reconstruction and 3D triangulation results across datasets.
For triangulation, Tracked preserves the object assignment established in the source view,
whereas Oracle independently establishes correspondence at each target view.
}
\label{tab:reconstruction_triangulation}
% \vspace{-5mm}
\end{table*}

We first evaluate how accurately PORT predicts the object-centric representation at a target viewpoint from a single source view. On TP-OBJ3D, TP-GROCERY, and CLEVR3D, we evaluate our object-level position, scale, and identity metrics, together with novel-view reconstruction quality.

% \textbf{Baselines:} \td{Our main baselines include: ...}
% LPWM uses particle-based representations containing explicit object states such as position and scale, but does not constrain a particular particle to remain associated with the same physical object across viewpoints. We analyze this lack of persistent correspondence in Appendix~\ref{app:lpwm_no_correspondence}. We therefore evaluate LPWM under both \emph{Oracle}, which independently rematches predicted particles to ground-truth objects at each target view, and \emph{Tracked}, which preserves the object assignment established in the source view. \td{OSRT is.., Zero-1-to-3 is...}
\textbf{Baselines:}
Our main baselines include LPWM~\citep{daniel2025lpwm}, a particle-based latent world model; OSRT~\citep{sajjadi2022object}, an object-centric novel-view synthesis model; and Zero-1-to-3~\citep{liu2023zero}, a diffusion-based single-image novel-view synthesis model. LPWM uses particle-based representations containing explicit object states such as position and scale,
but does not constrain a particular particle to remain associated with the same physical object across viewpoints (Appendix~\ref{app:lpwm_no_correspondence}).
We therefore evaluate LPWM under both \emph{Oracle}, which independently rematches predicted particles to ground-truth objects at each target view, and \emph{Tracked}, which preserves the object assignment established in the source view. As Zero-1-to-3 provides no object-level representation, we compare against it only on image-space metrics.

\textbf{Results:}
As shown in Table~\ref{tab:cross_view_transport}, PORT preserves correspondence without target-view oracle matching while maintaining low position and scale errors and high identity accuracy, matching or outperforming LPWM's oracle
geometric accuracy in several settings. On CLEVR3D, OSRT is accurate at viewpoints observed during training but degrades at unseen viewpoints, whereas PORT remains stable across the full viewpoint range, suggesting that it learns how object states transform with relative viewpoint changes rather than relying on viewpoint-specific associations (Appendix~\ref{app:viewpoint_generalization}).
Unlike diffusion-based NVS methods such as Zero-1-to-3, which primarily focus on camera-conditioned generation for visual fidelity rather than learning compact, persistent object-level latents, PORT targets these representations and is evaluated primarily on whether it supports geometric reasoning and downstream tasks.

\begin{figure*}[t]
% \vspace{-2mm}
\centering
\includegraphics[width=1\linewidth]{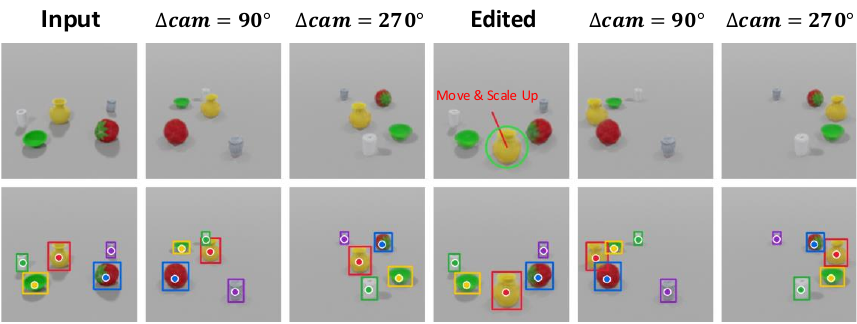}
% \vspace{-3mm}
\caption{\textbf{Cross-view transport and latent-space editing on TP-GROCERY.}
Left: from a single source image, PORT generates target views at relative
azimuths $\Delta_{\mathrm{cam}}=90^\circ$ and $270^\circ$ (top), while the
transported particles (bottom; color indicates the same particle across views)
preserve cross-view correspondence as their positions and scales change with
viewpoint. Right: after editing the jar in the source latent space by moving
and enlarging it, the edit is consistently reflected in all target views.
Videos are available on the \href{\projectpage}{project website}.}
\label{fig:main_qual}
% \vspace{-3mm}
\end{figure*}

As shown in Figure~\ref{fig:main_qual} (left), from a single source image,
PORT generates target views at different relative azimuths, while each
transported particle remains associated with the same object as its position
and scale change with the viewpoint.

% \subsection{Evaluating 3D Geometric Information in the Learned Representation}
\subsection{Evaluating 3D Geometric Information \rev{from Cross-View Object Predictions}}
\label{3d_geometry}
% We evaluate whether the learned representation captures 3D geometric structure
% from two perspectives: whether transported 2D object locations triangulate to a
% consistent 3D position, and whether a linear probe can effectively predict 3D
% position and depth from the frozen representation.
\rev{We assess the 3D geometric information in PORT’s cross-view object predictions in two ways. Triangulation tests whether each object’s predicted 2D locations across views are consistent with a single 3D position. Using a linear probe that receives no camera parameters, we compare the accuracy of 3D position and depth estimates from source-view representations with and without cross-view object predictions.}
% \vspace{-3mm}

\paragraph{Recovering 3D \rev{Positions} from Transported Object Locations.} We triangulate the predicted 2D locations of the same transported object across multiple viewpoints to estimate a single underlying 3D position;
\rev{the triangulation uses only the transported 2D positions and the calibrated
cameras,} and does not involve the compositing-ordering attribute $z_d$. As shown in
Table~\ref{tab:reconstruction_triangulation}, PORT achieves low 3D position error across datasets, with particularly accurate estimates in the $xy$ plane.
Most of the remaining error is concentrated along the $z$ axis as a systematic bias, which we analyze in Appendix~\ref{app:z_bias}. The triangulated object
positions can also be used to construct an object-level depth map from a single source image; detailed results and the full procedure are provided in Appendix~\ref{app:qualitative_depth}. These results show that the object locations predicted by PORT across viewpoints are geometrically consistent and sufficiently accurate to recover the underlying 3D position and depth.

\paragraph{Linear Probing of 3D Information.}
While triangulation evaluates the geometric consistency of cross-view 2D
locations, linear probing evaluates how well 3D position and depth 
% are encoded
% in the learned representation. 
are encoded in the representation space.
We freeze all trained models and train only a linear regressor on their
representations to predict each object's 3D position and depth. Details of the
probing protocol are provided in Appendix~\ref{app:linear_probing}.
As shown in Table~\ref{tab:linear_probing}, compared with using the source-view representation alone, augmenting it with
transported object states substantially reduces the 3D-position error from
$0.396$ to $0.140$ on TP-OBJ3D and from $0.316$ to $0.066$ on CLEVR3D,
indicating that the transported latents encode additional information about
the object's underlying 3D position and depth.
PORT also achieves low 3D-position and depth errors with a considerably lower-dimensional representation than OSRT and Patch AE, a non-object-centric autoencoder that represents an image as a grid of local latent features rather than explicit object entities.
In contrast, augmenting
LPWM with camera-conditioned rollouts yields little improvement, suggesting that correspondence-preserving cross-view states, rather than additional viewpoint predictions alone, make 3D information easier to recover with a linear probe.
Additional probing analyses and input ablations 
are provided in Appendix~\ref{app:linear_prob_analysis}, while a detailed comparison with LPWM rollouts is provided in Appendix~\ref{app:linear_probing_lpwm}.

% \begin{table}[t]
% \centering
% \small
% \setlength{\tabcolsep}{2pt}
% \begin{tabular}{lccccccc}
% \toprule
% \multirow{2}{*}{Probe Input}
% & \multirow{2}{*}{Dim.}
% & \multicolumn{3}{c}{\textbf{TP-OBJ3D}}
% & \multicolumn{3}{c}{\textbf{CLEVR3D}} \\
% \cmidrule(lr){3-5}
% \cmidrule(lr){6-8}
% &
% &
% 3D Pos. $\downarrow$
% & Raw Depth $\downarrow$
% & Rel. Depth $\downarrow$
% & 3D Pos. $\downarrow$
% & Raw Depth $\downarrow$
% & Rel. Depth $\downarrow$ \\
% \midrule
% Patch AE (local)$^\dagger$
% & 802
% & 0.311
% & 0.419
% & 0.180
% & 0.273
% & 0.292
% & 0.183 \\

% OSRT (slot)$^\dagger$
% & 1,538
% & 0.284
% & 0.425
% & 0.228
% & 0.259
% & 0.307
% & 0.171 \\

% LPWM, source only
% & 10
% & 0.462
% & 0.282
% & 0.306
% & 0.324
% & 0.276
% & 0.215 \\

% LPWM, + rollout
% & 20
% & 0.455
% & 0.301
% & 0.299
% & 0.320
% & 0.301
% & 0.214 \\

% PORT, source only
% & 10
% & 0.396
% & 0.244
% & 0.217
% & 0.316
% & 0.297
% & 0.193 \\

% \textbf{PORT, source + transported latents}
% & \textbf{20}
% & \textbf{0.140}
% & \textbf{0.191}
% & \textbf{0.076}
% & \textbf{0.066}
% & \textbf{0.225}
% & \textbf{0.045} \\

% \bottomrule
% \end{tabular}

% \caption{
% Linear probing results on TP-OBJ3D and CLEVR3D.
% 3D-position error measures the Euclidean distance to the ground-truth 3D object center.
% Raw-depth error measures the depth difference from the source-view camera, while relative-depth error measures the depth difference relative to the scene center.
% OSRT is provided with the ground-truth 2D object centroid as an oracle positional cue.
% }
% \label{tab:linear_probing}
% \end{table}

\begin{table}[t]
\centering
\small
\setlength{\tabcolsep}{2pt}
\begin{tabular}{@{}lccccccc@{}}
\toprule
\multirow{2}{*}{Probe Input}
& \multirow{2}{*}{Dim.}
& \multicolumn{3}{c}{\textbf{TP-OBJ3D}}
& \multicolumn{3}{c}{\textbf{CLEVR3D}} \\
\cmidrule(lr){3-5}
\cmidrule(lr){6-8}
&
&
3D Pos. $\downarrow$
& Raw Depth $\downarrow$
& Rel. Depth $\downarrow$
& 3D Pos. $\downarrow$
& Raw Depth $\downarrow$
& Rel. Depth $\downarrow$ \\
\midrule

Patch AE (local)$^\dagger$
& 802
& 0.311
& 0.419
& 0.180
& 0.273
& 0.292
& 0.183 \\

OSRT (slot)$^\dagger$
& 1,538
& 0.284
& 0.425
& 0.228
& 0.259
& 0.307
& 0.171 \\

\midrule

\begin{tabular}[c]{@{}ll@{}}
\multirow{2}{*}{\textit{LPWM}} & Source only \\
& + Rollout
\end{tabular}
&
\makecell{10 \\ 20}
&
\makecell{0.462 \\ 0.455}
&
\makecell{0.282 \\ 0.301}
&
\makecell{0.306 \\ 0.299}
&
\makecell{0.324 \\ 0.320}
&
\makecell{0.276 \\ 0.301}
&
\makecell{0.215 \\ 0.214}
\\

\midrule

\begin{tabular}[c]{@{}ll@{}}
\multirow{2}{*}{\textit{PORT}} & Source only \\
& \textbf{+ Transported}
\end{tabular}
&
\makecell{10 \\ \textbf{20}}
&
\makecell{0.396 \\ \textbf{0.140}}
&
\makecell{0.244 \\ \textbf{0.191}}
&
\makecell{0.217 \\ \textbf{0.076}}
&
\makecell{0.316 \\ \textbf{0.066}}
&
\makecell{0.297 \\ \textbf{0.225}}
&
\makecell{0.193 \\ \textbf{0.045}}
\\

\bottomrule
\end{tabular}

\caption{
Linear probing results on TP-OBJ3D and CLEVR3D.
3D-position error measures the Euclidean distance to the ground-truth 3D object center.
Raw-depth error measures the depth difference from the source-view camera, while relative-depth error measures the depth difference relative to the scene center.
$^\dagger$ denotes methods additionally provided with the ground-truth 2D object centroid as an oracle positional cue.
}
% \vspace{-5mm}
\label{tab:linear_probing}
\end{table}

\subsection{Downstream Tasks with Transported Representations}
\label{downstream}

% \td{Object-editing can also be considered a downstream task enabled by the representation, you can werite a line or two on that, refer to the appendix and videos on the website.}

% We evaluate whether transported latent particles generated by PORT from a single-view observation provide useful object representations for downstream manipulation on PandaPush, \td{a goal-conditioned multi-cube manipulation environment}. Each observation and goal image are encoded with a frozen DLP encoder. EC-Diffuser~\citep{qi2025ecdiffuser}, \td{an entity-centric diffusion-based behavioral cloning policy,} independently encodes two real-view images and feeds the resulting particle representations into an entity-centric Transformer. \td{We assess whether transporting particles to a target view with PORT, together with the resulting cross-view particle correspondences, provides a useful learning signal. Specifically, we concatenate corresponding particles along the feature dimension, rather than concatenating the two particle sets independently along the particle dimension, as in the original EC-Diffuser. This formulation also reduces the number of input entities. We use the official EC-Diffuser implementation and modify only its input representation.} In contrast, PORT encodes only a single source-view image and transports its particles to target-view particle states. Because the source and transported particles preserve object correspondence, representations of the same object across viewpoints are concatenated along the feature dimension and provided to the same Transformer policy.

\paragraph{Robotic Manipulation with Transported Representations.}

We evaluate whether particle representations transported by PORT from a single-view observation can substitute for an additional real camera observation in downstream manipulation on PandaPush~\citep{haramati2024entity}. Our baseline, EC-Diffuser~\citep{qi2025ecdiffuser}, is an entity-centric
diffusion-based behavioral cloning policy that uses object-centric particle representations from two real-view observations. We retain one real view and replace the second with particles transported by PORT from the source view.
Because correspondence is preserved by index, corresponding particles are concatenated along the feature dimension and provided to the same EC-Diffuser policy architecture, reducing the number of input entities. Additional details
are reported in Appendix~\ref{app:manipulation}.

\begin{table}[t]
\centering
\resizebox{.55\linewidth}{!}{
\begin{tabular}{lcc}
\toprule
Setting & Success (\%) $\uparrow$ & Rep. Time (ms) $\downarrow$ \\
\midrule
\rev{1R only} & \rev{$68.0 \pm 2.85$} & \rev{35.6} \\
\rev{1R + random T} & \rev{$26.3 \pm 2.15$} & \rev{35.6} \\
\midrule
EC-Diffuser (2R) & $77.1 \pm 1.82$ & 73.8 \\
PORT (1R+1T) & $77.1 \pm 1.88$ & 37.2 \\
PORT (1R+2T) & $79.6 \pm 2.12$ & 37.5 \\
\bottomrule
\end{tabular}
}
\caption{
PandaPush manipulation results.
R/T denote real-view/transported particle representations.
\rev{In the 1R + random T control, we replace T with particles sampled from the DLP prior.}
We report the success rate (mean $\pm$ std.\ over five seeds) and representation construction time.
}
\label{tab:manipulation}
% \vspace{-3mm}
\end{table}

\begin{figure*}[t]
% \vspace{-2mm}
\centering
\includegraphics[width=1.0\linewidth]{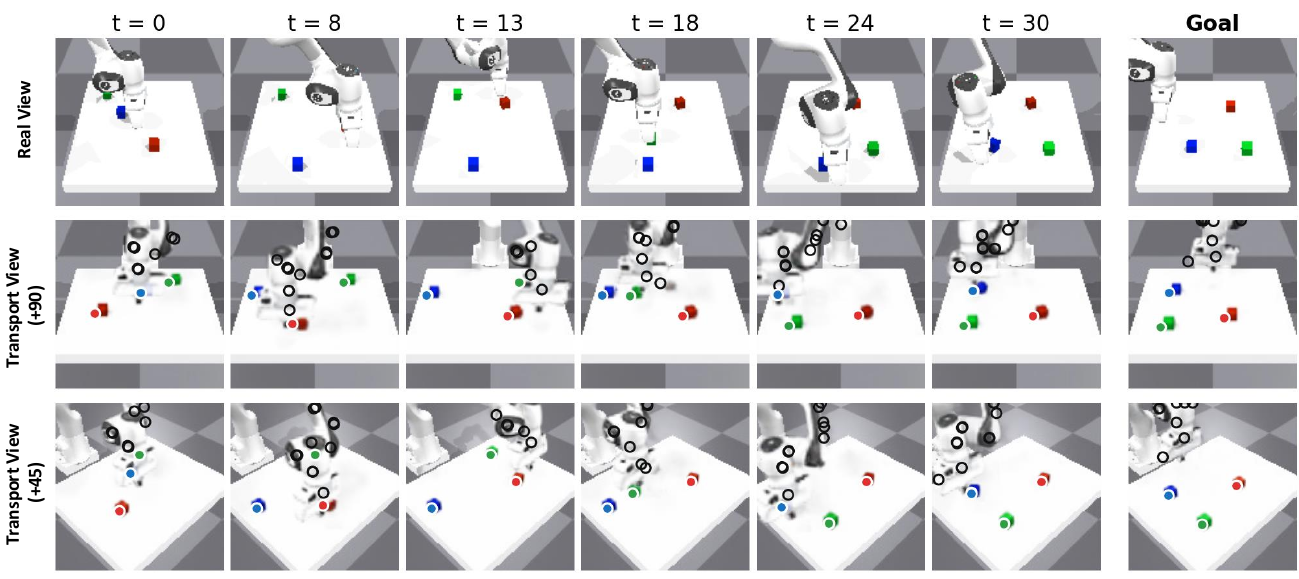}
% \vspace{-3mm}
\caption{\textbf{Cross-view transport of object representations during a
PandaPush rollout}.
The top row shows real camera observations at selected timesteps.
The middle and bottom rows show decoded views of particles transported
from each observation to relative azimuths of $+90^\circ$ and $+45^\circ$,
respectively. Circular markers indicate the 2D positions of the transported
particles. The rightmost column shows the goal observation and the two
decoded target views generated from it. The policy takes particle
representations as input, and the decoded views are shown for visualization.}
\label{fig:rollout}
% \vspace{-3mm}
\end{figure*}

As shown in Table~\ref{tab:manipulation}, adding PORT's transported
particles to a single real view raises the mean success rate from
$68.0\%$ to $77.1\%$, matching EC-Diffuser with two real views over five seeds while roughly halving the time needed to construct the multi-view
representation. \rev{Adding the same number of random particles yields
only $26.3\%$, indicating that increasing the number of input features
alone does not explain the gain.} Adding particles transported to one
more target viewpoint raises the success rate to $79.6\%$ with almost
no additional representation-construction time. These results show that
transported particle representations can efficiently substitute for
additional real-view representations while maintaining manipulation
performance. 
Figure~\ref{fig:rollout} visualizes the transported
representations the policy acts on during a rollout. As the robot pushes the cubes, the transported particle of each cube stays on that cube in both target views, and the particles on the robot arm move with the arm. When the gripper partially covers a cube in the real view (e.g., the green cube at $t=18$), the transported views still place that cube consistently with the others, and by $t=30$ the transported layouts closely match those transported from the goal observation. Qualitative rollouts are provided in
Appendix~\ref{app:qualitative_rollout}, and videos are available on our
\href{https://baekseunghyup.github.io/PORT-website/}{project website}.

We further analyze object localization under robot-arm occlusion to understand why transported representations can substitute for real target-view observations (Appendix~\ref{app:manipulation_occlusion}). Details of the
manipulation task, data collection, policy training, and evaluation protocol are provided in Appendix~\ref{app:manipulation}, while the ablation on
multi-view representation encoding is reported in
Appendix~\ref{app:ablation_particle_id}.

\paragraph{Gaussian Splatting with Transported Views.}
Combining latent particles with Gaussian Splatting enables object-level representations of 3D scenes~\citep{He_2027_WACV}. Starting from a single RGB image, PORT transports the source object latents to multiple target viewpoints and decodes an RGB image and particle-wise masks at each viewpoint. The generated RGB images can be used directly as input to an existing Gaussian Splatting pipeline, and the particle-wise masks can be used to construct object-level 3D masks without separate segmentation models or per-view mask annotations.
Results and experimental settings are provided in Appendix~\ref{app:gaussian_splatting}.

% \paragraph{Object-Level Scene Editing.}
% Because PORT transports an interpretable particle representation, edits
% applied to individual objects in the source view---moving, rescaling, or
% removing an object---propagate consistently to all target viewpoints and to
% the resulting 3D scene. Detailed examples are provided in
% Appendix~\ref{app:gs_edit}. Additional qualitative videos are available on our
% \href{https://baekseunghyup.github.io/PORT-website/}{project website}.
\paragraph{Object-Level Scene Editing.}
Because PORT transports an interpretable particle representation, object-level
edits in the source view, such as moving, rescaling, or removing an object, can
be propagated consistently to target viewpoints
(Figure~\ref{fig:main_qual}, right) and to the resulting 3D scene
(Appendix~\ref{app:gs_edit}).
For example, when we move an object in the source view to create a scene
configuration absent from the training data, the object is occluded at some
target viewpoints and reappears as the camera rotates, illustrating how PORT
predicts viewpoint-dependent visibility after editing
(Appendix~\ref{app:qualitative_editing}, Figure~\ref{fig:scene_editing}).
The consistency of these edits across viewpoint changes suggests that PORT
transports object states according to the viewpoint condition rather than
simply reproducing a fixed scene configuration.
Additional qualitative videos are available on our
\href{https://baekseunghyup.github.io/PORT-website/}{project website}.

% \newpage
\section{Conclusion}
\label{sec:Conclusion}
We introduce Particle-based Object Representation Transport (PORT), which
transports object-centric latents from a single image to novel viewpoints
conditioned on the relative camera viewpoint. PORT predicts view-dependent
geometry and appearance while preserving object correspondence, supporting
view synthesis and object-level reasoning. Consistent with our hypothesis,
transported object states improve 3D position and depth estimates over
source-view latents alone, indicating that the learned latents capture 3D
geometry. These transported latents can also serve as multi-view
representations for downstream tasks such as robotic manipulation via
imitation learning.

\textbf{Limitations \& Future Work:}
Our main experiments test this hypothesis using relative azimuth alone.
PORT can also be trained with more general relative camera poses, with
lower reconstruction quality for free poses than for ring-based settings
(Appendix~\ref{app:camera_conditioning}).
It estimates target-view extent less accurately for strongly asymmetric
objects and struggles to recover objects unseen in the source view
(Appendix~\ref{app:qualitative_failure}).
Evaluation uses synthetic scenes, and real-world use depends on the
encoder's ability to decompose complex scenes.
Future work will broaden the training pose distribution and evaluate PORT
on moving-camera sequences, diverse real-world datasets, and additional
downstream tasks.

\section*{Acknowledgments}
This work was supported by the Institute of Information \& Communications Technology Planning \& Evaluation (IITP) grant funded by the Korean government (MSIT) under Grant RS-2025-02263977 (Development of Communication Platform supporting User Anonymization and Finger Spelling-Based Input Interface for Protecting the Privacy of Deaf Individuals) and by the National Research Foundation of Korea(NRF) grant funded by the Korean government(MSIT)(No. RS-2026-25476101).

% \clearpage
\bibliography{iclr2027_conference}
\bibliographystyle{iclr2027_conference}

% \appendix
\clearpage
\appendix
\section{Appendix}
%----------------------------------------
\subsection{AI use Statement}
We used large language models (LLMs) to assist with writing and language refinement. All AI-assisted content was reviewed and approved by the authors.

\subsection{Loss and Training Details}
\label{app:Loss}

The complete training objective defined in the main paper consists of source-view reconstruction, transported target-view reconstruction, DLP latent regularization, and a transport Chamfer loss. In this section, we provide the detailed formulation of each loss term. The reconstruction and latent regularization terms follow the single-image formulation of DLPv3/LPWM, while the transport Chamfer loss provides additional cross-view particle-space alignment.

\paragraph{Reconstruction Loss.}
Given a source image $I^{\mathrm{src}}$, the source particles inferred by the encoder are rendered by the decoder to obtain the source reconstruction $\hat I^{\mathrm{src}}$. The source-view reconstruction loss is defined as
\[
\mathcal{L}_{\mathrm{rec}}^{\mathrm{src}}
=
\ell_{\mathrm{rec}}
\left(
I^{\mathrm{src}},
\hat I^{\mathrm{src}}
\right),
\]
where $\ell_{\mathrm{rec}}$ denotes the image reconstruction loss.

For each source view, we construct a set of $N$ transported reconstruction targets consisting of the available target views together with the source view itself under the identity camera condition $\Delta_{\mathrm{cam}}=0$. The transported target-view reconstruction loss is
\[
\mathcal{L}_{\mathrm{rec}}^{\mathrm{tgt}}
=
\frac{1}{N}
\sum_{j=1}^{N}
\ell_{\mathrm{rec}}
\left(
I_j^{\mathrm{tgt}},
\hat I_j^{\mathrm{tgt}}
\right),
\]
where $\hat I_j^{\mathrm{tgt}}$ is obtained by transporting the source particles to the $j$-th target viewpoint and rendering the transported representation with the same decoder. The identity target encourages ParticleTransporter to preserve the source latent state when no viewpoint change is applied.

\paragraph{DLP Latent Regularization.}
The source posterior is regularized using the standard DLPv3/LPWM~\citep{daniel2025lpwm} latent objective. Specifically, the position-related latent variables, scale, depth, and appearance features are regularized using Gaussian priors, while the transparency attribute is regularized using a Beta prior. The background latent is regularized separately with a Gaussian prior. The keypoint proposal follows the position-prior formulation of DLP.

\paragraph{Transport Chamfer Loss.}
The transport Chamfer loss $\mathcal{L}_{\mathrm{TC}}$ provides particle-space alignment between the transported representation and the representation
inferred directly from the corresponding target image. It is a bidirectional Chamfer distance between the two particle sets, in which nearest neighbors are
found by 2D position, distances are computed over all particle attributes, and each pair is weighted by the transparency of the reference particle.

For each target image $I_j^{\mathrm{tgt}}$, we obtain a reference foreground particle set
$\tilde Z_j^{\mathrm{tgt}}$ using the same encoder. Stop-gradient is applied to this branch such that the target particles serve only as reference particles for transport alignment. Let
$\hat Z_j^{\mathrm{tgt}}$ denote the transported foreground particle set. We match the two particle sets using bidirectional nearest-neighbor matching based on their 2D positions. Omitting the target-view index $j$ for clarity, the two matching functions are
\[
\pi(i)
=
\arg\min_{k}
\left\|
\hat z_{p}^{\,i}
-
\tilde z_{p}^{\,k}
\right\|_2^2,
\qquad
\rho(k)
=
\arg\min_{i}
\left\|
\hat z_{p}^{\,i}
-
\tilde z_{p}^{\,k}
\right\|_2^2.
\]

For each matched pair, we minimize the discrepancy in position, scale, depth, transparency, and appearance. Each pair is weighted by the transparency of the target-side particle so that inactive target particles contribute less to the alignment objective. For the $j$-th target view, we define
\[
\begin{aligned}
\mathcal{L}_{\mathrm{TC}}^{(j)}
=
&\sum_{i}
\tilde z_{t}^{\,\pi(i)}
\sum_{\mathrm{att}\in\{p,s,d,t,f\}}
\left\|
\hat z_{\mathrm{att}}^{\,i}
-
\tilde z_{\mathrm{att}}^{\,\pi(i)}
\right\|_2^2 \\
&+
\sum_{k}
\tilde z_{t}^{\,k}
\sum_{\mathrm{att}\in\{p,s,d,t,f\}}
\left\|
\hat z_{\mathrm{att}}^{\,\rho(k)}
-
\tilde z_{\mathrm{att}}^{\,k}
\right\|_2^2 .
\end{aligned}
\]
The transport Chamfer loss is then averaged across the target views:
\[
\mathcal{L}_{\mathrm{TC}}
=
\frac{1}{N}
\sum_{j=1}^{N}
\mathcal{L}_{\mathrm{TC}}^{(j)}.
\]
The matching is not assumed to be injective and is recomputed for each training sample. Gradients are propagated only through the transported branch. For datasets where particle-space alignment is not used, we set $\lambda_{\mathrm{TC}}=0$.

\paragraph{Training and Optimization Details.}
Training begins with a short warm-up stage in which ParticleTransporter is disabled and only the source-view DLP objective is optimized. After warm-up, ParticleTransporter is enabled, and the encoder, ParticleTransporter, and decoder are optimized jointly end to end.
We use Adam~\citep{adam_14} with $\beta_1=0.9$, $\beta_2=0.999$, and $\epsilon=10^{-6}$. The learning rate is fixed to $8\times10^{-5}$ throughout training, with no weight decay or learning-rate scheduling.
All transport MLPs use a hidden dimension of 256. The scene-context transformer uses a model dimension of 64 with one Transformer layer, four attention heads, a feed-forward dimension of 128, and dropout of 0.1, with pre-normalization.
All experiments were conducted using two NVIDIA RTX 4500 Ada Generation or
RTX 5000 Ada Generation GPUs. Training each PORT model required approximately
1--2 days, depending on the dataset configuration.

Here, $L$ denotes the number of particles used for transport, while Top-$k$
denotes the number retained after confidence-based filtering, for example
using particle variance scores. Dataset-specific training configurations,
including the number of transported particles, reconstruction objective, use
of the transport Chamfer loss, batch size, and training duration, are
summarized in Table~\ref{tab:training_config}.

\begin{table}[t]
\centering
\caption{Dataset-specific training configurations.}
\label{tab:training_config}
\resizebox{\linewidth}{!}{
\begin{tabular}{lcccc}
\toprule
\textbf{Configuration}
& \textbf{TP-OBJ3D}
& \textbf{CLEVR3D}
& \textbf{TP-GROCERY}
& \textbf{PandaPush} \\
\midrule

Resolution
& $128{\times}128$
& $128{\times}128$
& $128{\times}128$
& $128{\times}128$ \\

Keypoint proposals
& 64 & 64 & 64 & 64 \\

Posterior particles $M$
& 64 & 64 & 64 & 64 \\

Transport particles $L$
& 12 & 12 & 12 & 25 \\

Top-$k$
& 10 & 10 & 10 & 20 \\

Reconstruction loss
& MSE $+$ 0.1 VGG
& MSE $+$ 0.1 VGG
& MSE $+$ 0.1 VGG
& MSE \\

Reconstruction $\lambda_{\mathrm{rec}}$
& 1.0 & 1.0 & 1.0 & 1.0 \\

KL $\lambda_{\mathrm{KL}}$
& 0.08 & 0.08 & 0.08 & 0.04 \\

Transport Chamfer $\lambda_{\mathrm{TC}}$
& 0 & 0 & 0.1 & 0.1 \\

Batch size
& 16 & 16 & 2 & 8 \\

Epochs
& 220 & 100 & 220 & 100 \\

\bottomrule
\end{tabular}
}
\end{table}

\subsection{Dataset and Evaluation Details}
\label{app:data_eval}

\subsubsection{Multi-view Transport Dataset Generation Protocol}
\label{app:Dataset_protocol}

To quantitatively evaluate object-centric representation transport across viewpoint changes, we build a multi-view dataset generation protocol using Kubric ~\citep{greff2022kubric} as the rendering and simulation backend. The goal of this protocol is to preserve object identity consistently across viewpoints while providing object-level geometric annotations, including 2D and 3D object positions. This enables direct evaluation of how accurately individual object states are transported across viewpoints, beyond pixel-level reconstruction quality.

\paragraph{Scene generation.}
Each scene is composed of either primitive objects or 3D mesh assets from ShapeNetCore.v2~\citep{chang2015shapenet}. In the primitive setting, we use spheres and cubes and sample their colors, materials, scales, positions, and orientations. For ShapeNet-based scenes, the object categories, number of objects, object scale, and category sampling strategy can be controlled for each dataset configuration. Objects are placed within a predefined workspace using rejection sampling to avoid substantial overlap, and each object is assigned a random rotation around the vertical axis while being placed on the ground plane. This design allows us to generate scenes ranging from simple primitive compositions to more complex scenes containing diverse 3D mesh objects within the same generation framework.

\paragraph{Multi-view camera sampling.}
For each episode, we construct a camera ring around a fixed scene and place multiple cameras along the ring. We first sample the camera radius and elevation and then randomly sample an initial azimuth $\theta_0$ for each episode. The azimuth of the $v$-th viewpoint is defined as
\begin{equation*}
    \theta_v = \theta_0 + v\Delta\theta,
\end{equation*}
where $\Delta\theta$ denotes the angular spacing between adjacent viewpoints for a given dataset configuration. Consequently, the absolute camera orientation varies across episodes, while the relative camera transformation between any pair of viewpoints is precisely controlled. All viewpoints share the same camera intrinsics, such that the variation across views is induced by changes in camera extrinsics. This construction allows the model to be trained and evaluated over controlled relative viewpoint changes without depending on a fixed absolute orientation.

\paragraph{Cross-view object annotations.}
Within an episode, each physical object retains the same instance identity across all viewpoints. For every view, we store the RGB image and an instance segmentation mask, where the segmentation ID associated with each object remains consistent across views. This provides direct correspondence between the same object in source and target views without requiring additional object-matching heuristics.

We additionally store the camera intrinsic and extrinsic parameters, the world-space 3D position of each object, and its projected 2D position in each view. The 2D position is obtained by projecting the object's 3D location through the corresponding camera model and is therefore defined even when the object is partially occluded by another object. These annotations support evaluation of transported object position, persistent cross-view identity, viewpoint-dependent scale changes, and 3D geometry recovered from multiple transported viewpoints.

\paragraph{Deterministic scene regeneration and viewpoint extension.}
Each episode is generated deterministically from a fixed random seed. Reusing the same seed therefore reproduces the same object identities, appearances, poses, placements, and overall scene configuration. This allows an existing scene to be re-rendered from additional camera viewpoints without changing its underlying object configuration, while the metadata for the newly rendered views can be appended to the existing episode.

This functionality enables multi-view configurations with different angular resolutions to be generated from the same scene distribution. For example, sparse configurations can use larger angular intervals, whereas denser configurations for analysis or visualization can sample the same $360^\circ$ camera trajectory at finer angular intervals. The protocol therefore allows scene complexity and viewpoint density to be controlled independently within a unified framework for evaluating cross-view transport.

Overall, the proposed generation protocol combines (1) controllable scene composition, (2) precisely specified relative camera transformations, (3) persistent cross-view object identity, and (4) object-level 2D and 3D geometric ground truth. These properties provide the basis for constructing evaluation datasets that directly measure how accurately object representations are transported across viewpoint changes.

\subsubsection{Dataset Details}
\label{app:datasets}
We evaluate on TP-OBJ3D, TP-Grocery, CLEVR3D, and PandaPush.
Here, we provide additional details on dataset construction and the ground truth used for evaluation.

\textbf{TP-OBJ3D} is a multi-view extension of OBJ3D~\citep{lin2020improving}, constructed to support object-level cross-view evaluation.
Scenes are rendered with Kubric~\citep{greff2022kubric} at $128\times128$ resolution and contain multiple spheres and cubes with colors and materials sampled following the OBJ3D setup.
Each scene is observed from six static cameras arranged on a ring with $60^\circ$ azimuth spacing.
The camera radius, elevation, and base azimuth are randomized per scene, while the scene configuration remains fixed across views.
Camera intrinsics and extrinsics are stored for every view, allowing the relative camera transformation to be recovered exactly.
The training and validation splits contain 4,000 and 1,000 scenes, respectively.
We additionally construct a held-out evaluation split of 1,000 scenes containing cross-view consistent instance identities, instance segmentation masks, object 3D centers, and their projected 2D centers in each view.
These object-level annotations are used exclusively for evaluation and are not used during training.

\textbf{TP-GROCERY} is a multi-view dataset constructed to evaluate object-level cross-view transport on more complex everyday objects beyond simple primitives. It follows the same scene and rendering protocol as TP-OBJ3D, while replacing spheres and cubes with five ShapeNetV2~\citep{chang2015shapenet} categories---bowl, jar, bottle, can, and trash bin---together with eight scanned fruit objects from the YCB Object Set~\citep{calli2015ycb}. The YCB subset consists of fixed instances of apple, orange, lemon, peach, pear, plum, strawberry, and banana, which are preprocessed to follow the same coordinate and normalization convention as the ShapeNet assets.

Each scene contains 3--6 objects selected from different categories. Rather than sampling object categories independently, we cycle through a shuffled category order so that objects within the same scene come from distinct categories. Objects are placed upright on the ground plane with randomized yaw, using rejection sampling to avoid overlapping footprints. Scenes are rendered with Kubric~\citep{greff2022kubric} at $128\times128$ resolution using the same neutral background and lighting configuration as TP-OBJ3D.

Each scene is observed from 12 static cameras arranged on a ring with $30^\circ$ azimuth spacing, covering the full $360^\circ$. The camera radius, elevation, and base azimuth are randomized per scene, while the angular spacing between views remains fixed, allowing the relative camera transformation between any source--target pair to be recovered exactly. Camera intrinsics and extrinsics are stored for every view.

TP-GROCERY contains 4,000 training scenes, 500 validation scenes, and 1,000 held-out test scenes, generated using disjoint random seeds. For all splits, we store cross-view consistent instance identities, instance segmentation masks, depth, object world-space 3D centers, analytically projected 2D centers for every view, and complete camera calibration. The projected 2D centers are defined independently of visibility, enabling object localization to be evaluated even under partial or complete occlusion. These object-level annotations are used exclusively for evaluation and are not used to train either the representation or transport model.

\textbf{CLEVR3D}~\citep{stelzner2021decomposing} consists of scenes composed of CLEVR primitives observed from multiple viewpoints. Each scene contains up to ten objects, including spheres, cylinders, and cubes with two possible sizes. Each scene is rendered from three cameras separated by approximately $120^\circ$ in azimuth. Small perturbations in camera azimuth, radius, and elevation are applied independently across scenes, while all cameras are oriented toward the scene center. The original images are rendered at $240\times320$ resolution; we take the central $240\times240$ crop and resize it to $128\times128$ for both training and evaluation. We train on scenes containing at most six objects and evaluate on the held-out test split (scene index $\geq 85{,}000$), restricted to scenes containing at most six objects and complete observations from all three viewpoints.

All object-level ground truth is derived directly from the simulator metadata provided with CLEVR3D, rather than from learned detectors or cross-view matching heuristics. The metadata contains the world-space 3D position, shape, size, and orientation of each object, together with the camera positions and per-object instance segmentation masks. Using this information, we reconstruct the corresponding look-at camera model and analytically project the stored 3D center of each object into each viewpoint to obtain 2D position ground truth. We validate the reconstructed projection against the pixel coordinates provided by the dataset and obtain a maximum discrepancy of $0.375$ pixels in our $128\times128$ image space.

For scale evaluation, we compute an amodal 2D bounding box by projecting the known 3D geometry of each object into the corresponding camera view. Specifically, we project sampled surface points for spheres, rotated 3D corners for cubes, and points sampled along the two end circles for cylinders, using the object size and orientation stored in the metadata. Because these quantities are computed from the underlying simulator state, they remain well-defined even when an object is partially occluded by another object. Persistent object identity is obtained from the provided instance segmentation masks, where the same simulator entity index identifies the same object across all three viewpoints. The stored world-space object centers are additionally used as ground truth for evaluating 3D positions recovered through triangulation.

The reconstructed analytic camera model also allows us to evaluate geometric transport at intermediate azimuths between the three rendered viewpoints. During training, the model observes only the three approximately $120^\circ$-separated viewpoints, while additional azimuths used for continuous-view transport analysis remain unseen during training.

\textbf{PandaPush}~\citep{haramati2024entity,qi2025ecdiffuser} is an Isaac Gym-based robotic manipulation environment~\citep{makoviychuk2021isaac} in which a Franka Panda robot pushes three colored cubes toward target configurations. We retain the original physical environment, robot dynamics, action space, and task definition, while modifying only the camera configuration to match our view-transport setting.

The original EC-Diffuser setup uses two fixed cameras placed at different positions and heights. We do not use these cameras. Instead, we configure cameras on a common ring such that they share the same radius and height and differ only in azimuth. Specifically, the cameras are placed at a radius of $0.8$\,m and a height of $1.75$\,m, with azimuths of $0^\circ$, $-45^\circ$, and $-90^\circ$. This configuration isolates azimuthal viewpoint changes and aligns with our transport formulation, which transforms source-view object representations according to relative camera azimuth. We configure these viewpoints using the ring-camera functionality provided in the released EC-Diffuser code.

All cameras use a resolution of $128\times128$ and a $35^\circ$ field of view. We generate 2,448 episodes by rolling out the officially released pretrained EC-Diffuser policy checkpoint~\citep{qi2025ecdiffuser}, with each episode containing 100 simulation frames. At every timestep, the three cameras simultaneously observe the same simulator state, ensuring that the multi-view observations are temporally aligned and share identical robot and object configurations. Although we also collected a denser camera-ring configuration during dataset development, all PandaPush experiments reported in this paper use only these three viewpoints.

We use PandaPush as a downstream benchmark to evaluate whether the learned object-centric representation and transported views are useful for robotic manipulation, rather than for object-level geometric evaluation.

\subsubsection{Evaluation Metrics}
\label{app:metrics}

\begin{figure*}
\includegraphics[width=\linewidth]{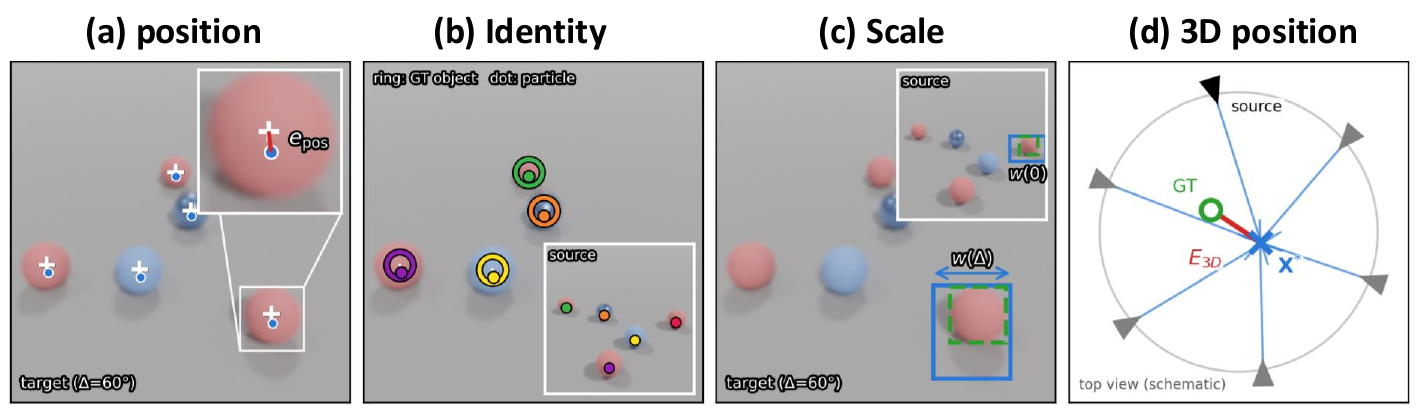}
\caption{\textbf{Evaluation Metric overview.} From left to right: (a) position error, (b) identity preservation, (c) scale consistency, and (d) 3D position error estimated via multi-view triangulation.}
\label{fig:metric}
\end{figure*}

\textbf{Source-object matching.}
For each source view, we first establish correspondences between inferred foreground object representations and ground-truth objects. We use the term \emph{object representation} to refer generically to an indexed object-level representation produced by a model; in our model, each object representation corresponds to a particle. We convert each representation's normalized 2D position to pixel coordinates in the $128\times128$ image space, and perform an injective Hungarian assignment between active foreground object representations and observable ground-truth objects using Euclidean pixel distance as the matching cost. Among the resulting representation--object pairs, we retain only those with a source-view localization error of at most 8 pixels as valid source anchors.

Once a source object representation $k$ is anchored to a ground-truth object $i$, we track the same representation index $k$ after transport to all target viewpoints. Thus, correspondence is not re-established independently at each target view; instead, the source-view representation--object association defines which physical object the transported representation is expected to represent. This source anchoring is shared across the position, scale, identity, and triangulated 3D position metrics.

\textbf{Image reconstruction.}
We report PSNR, SSIM, and LPIPS to evaluate target-view image reconstruction quality. These metrics provide the standard image-space comparison used by novel-view synthesis methods, while the object-level metrics below evaluate properties that are not directly exposed by image-space representations.

\textbf{2D position error.}
For an object representation $k$ anchored to ground-truth object $i$ in the source view, we measure the Euclidean distance between the transported representation position $\hat{p}_k(\Delta)$ at target viewpoint $\Delta$ and the ground-truth image-plane center $c_i(\Delta)$ of the same object:

\begin{equation*}
    e_{\mathrm{pos}}(k,i,\Delta)
    =
    \left\|
        \hat{p}_k(\Delta)-c_i(\Delta)
    \right\|_2.
\end{equation*}

The error is computed in pixels in the $128\times128$ image space and aggregated over evaluated objects and target viewpoints. This metric measures how accurately each object's position is transported across viewpoint changes while preserving the source-established correspondence.

\textbf{Identity accuracy.}
Accurate target-view localization alone does not guarantee that an object representation associated with a physical object in the source view continues to represent the same object after a viewpoint change. 

At each target viewpoint, transported object representations are matched to observable ground-truth objects using an injective Hungarian assignment based on Euclidean pixel distance. If object representation $k$ is anchored to ground-truth object $i$ in the source view, identity is considered correctly preserved only when the same representation index $k$ is assigned to the same object $i$ in the target view.
Identity accuracy is defined as the fraction of evaluated source-anchored object representations whose identities are preserved:
\begin{equation*}
    \mathrm{Acc}_{\mathrm{id}}
    =
    \frac{
        \#\text{ correctly preserved identities}
    }{
        \#\text{ evaluated source-anchored representations}
    }.
\end{equation*}

The target-view assignment is injective, so each ground-truth object can be assigned to at most one predicted representation. Consequently, swaps in object identity across representations are counted as identity errors. This metric therefore measures whether the physical-object correspondence established in the source view is preserved by the same representation index after transport.

\textbf{Scale-consistency error.}
We evaluate whether the 2D extent of each object representation changes consistently with the projected extent of the corresponding ground-truth object across viewpoints. We define the ground-truth scale using the analytic amodal 2D bounding box obtained by projecting the object's known 3D geometry into each camera view. Let $w_i^{\mathrm{GT},s}$ and $h_i^{\mathrm{GT},s}$ denote the ground-truth bounding-box width and height of object $i$ in the source view, and $w_i^{\mathrm{GT},t}$ and $h_i^{\mathrm{GT},t}$ those in the target view. The per-axis ground-truth scale ratios are

\begin{equation*}
    \rho_i^w
    =
    \frac{w_i^{\mathrm{GT},t}}
         {w_i^{\mathrm{GT},s}},
    \qquad
    \rho_i^h
    =
    \frac{h_i^{\mathrm{GT},t}}
         {h_i^{\mathrm{GT},s}}.
\end{equation*}

This definition captures not only perspective-induced size changes but also viewpoint-dependent changes in the object's projected silhouette.

On the model side, object extent is measured from the axis-aligned bounding box of the pre-compositing alpha mask produced by each object representation. The mask is taken before depth compositing across representations, and pixels with alpha values of at least $0.05$ are included. Let $w_k^s$ and $h_k^s$ denote the bounding-box width and height of representation $k$ in the source view, and $w_k^t$ and $h_k^t$ those after transport to the target view.
We measure the discrepancy between the predicted and ground-truth source-to-target extent ratios in log-ratio space:

\begin{equation*}
    e_{\mathrm{scale}}(k,i)
    =
    \frac{1}{2}
    \left(
    \left|
        \log_2
        \frac{w_k^t / w_k^s}
             {\rho_i^w}
    \right|
    +
    \left|
        \log_2
        \frac{h_k^t / h_k^s}
             {\rho_i^h}
    \right|
    \right).
\end{equation*}

The log-ratio formulation treats over- and under-estimation symmetrically in multiplicative scale, while the use of source-to-target ratios makes the metric independent of the absolute scale of the model-side readout. Let $m$ denote the median log-ratio error over all evaluated pairs. We report the final scale error as a multiplicative deviation in percentage:

\begin{equation*}
    E_{\mathrm{scale}}(\%)
    =
    100\left(2^m-1\right).
\end{equation*}

Ground-truth amodal bounding boxes are computed from the known 3D geometry and orientation of each object. For TP-OBJ3D, we project surface samples for spheres and the eight oriented corners for cubes. For CLEVR3D, we additionally project points along the two end circles of cylinders. We validate the analytic bounding boxes against rendered segmentation masks for unoccluded objects; on the dense TP-OBJ3D split, the median analytic-to-mask bounding-box ratios for cubes are $0.997$ and $1.000$ for width and height, respectively. Analytic projections similarly agree closely with rendered object extents for spheres, cylinders, and cubes in CLEVR3D.
\begin{figure*}
\includegraphics[width=\linewidth]{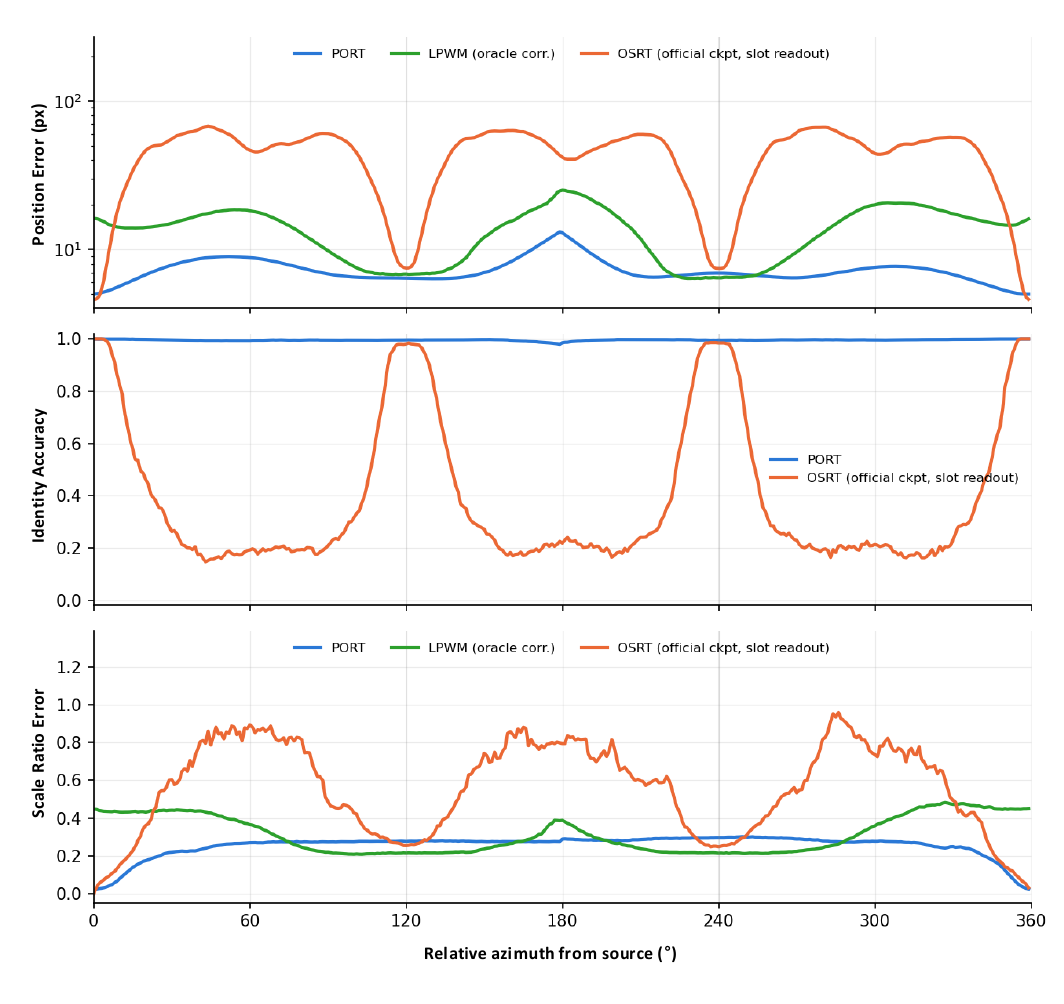}
\caption{\textbf{Object-level evaluation across relative camera azimuths on CLEVR3D.}
From top to bottom, we report position error, identity accuracy, and scale ratio error, comparing PORT with LPWM (oracle correspondence) and OSRT (official checkpoint). Gray vertical lines indicate the relative viewpoints used for training. PORT maintains high identity consistency while stably transporting position and scale across the full azimuth range, whereas the comparison methods degrade as the target viewpoint moves farther from the training viewpoints.}
\label{fig:viewpoint_generalization}
\end{figure*}

\textbf{Oracle-correspondence evaluation.}
In the default object-level evaluation, we track the index of each object representation anchored to a ground-truth object in the source view across target viewpoints. This protocol therefore evaluates geometric accuracy while preserving the source-established cross-view correspondence.
Some baselines do not maintain a consistent object-representation index across viewpoints, making the same index-tracked protocol inapplicable. To evaluate the geometric representation quality of such models, we additionally use an oracle-correspondence protocol.

In the oracle setting, active object representations are independently matched to observable ground-truth objects at each target viewpoint using an injective Hungarian assignment with Euclidean 2D position as the matching cost. The resulting target-view correspondences are used to compute position and scale errors. For triangulation, the 2D position of the representation independently matched to the same ground-truth object at each viewpoint is used to construct the corresponding camera ray. Identity accuracy is computed only under the index-tracked protocol.

\textbf{Seen and unseen viewpoints.}
We report object-level metrics separately for seen and unseen viewpoints
based on the source-to-target relative azimuth.
Seen offsets are those used during training, and unseen offsets are the
remaining angles in the evaluation sweep.
We sweep the full $360^\circ$ at intervals of $2^\circ$, $10^\circ$, and
$1^\circ$ for TP-OBJ3D, TP-GROCERY, and CLEVR3D, respectively.
The corresponding training offsets are spaced $60^\circ$, $30^\circ$, and
nominally $120^\circ$ apart.
For CLEVR3D, the training camera poses include small perturbations in
azimuth, elevation, and radius (Appendix~\ref{app:datasets}), so we use
the nominal relative azimuth offsets to define the seen split.
All evaluations use held-out scenes.
The seen split tests generalization to new scenes at familiar relative
azimuths, while the unseen split also tests generalization to intermediate
relative azimuths.

\subsection{Cross-View Generalization and Correspondence Analysis}
\label{app:transport}

\subsubsection{Viewpoint Generalization}
\label{app:viewpoint_generalization}
We evaluate cross-view generalization on the CLEVR3D test set by sweeping the relative camera viewpoint at $1^\circ$ intervals, covering both the viewpoints observed during training ($0^\circ$, $120^\circ$, and $240^\circ$) and the unseen viewpoints between them. Since OSRT slots do not explicitly encode 2D position, we obtain a positional readout for each slot from the weighted centroid of its decoder attention map when rendering from the queried camera. As shown in Figure~\ref{fig:viewpoint_generalization}, OSRT produces strong reconstructions and meaningful object-level readouts near the viewpoints observed during training, but its reconstruction quality and object-level position, scale, and identity measurements degrade substantially at unseen viewpoints.

\begin{figure*}
\includegraphics[width=\linewidth]{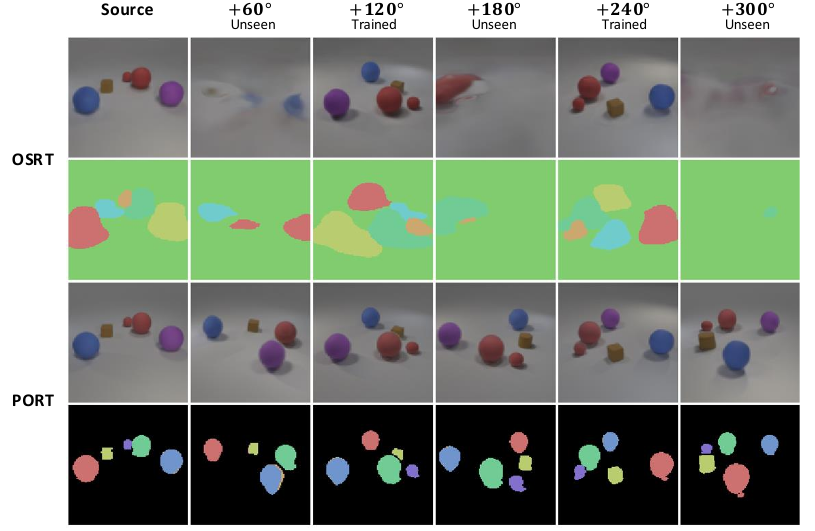}
\caption{\textbf{Qualitative comparison on CLEVR3D.}
The top two rows show OSRT's generated target-view images and mask maps, while the bottom two rows show PORT's generated target-view images and mask maps. OSRT degrades at unseen viewpoints, whereas PORT maintains coherent generation and object-level decomposition.}
\label{fig:osrt_vs_port}
\end{figure*}

This behavior can be understood from how the two models represent viewpoint changes. In OSRT, the slot representation itself is view-agnostic, while viewpoint variation is modeled implicitly within the decoder conditioned on the query rays. With only three sparse training viewpoints, the decoder therefore receives direct supervision only around a narrow distribution of ray configurations and must generalize to unseen ray configurations between them. In contrast, PORT explicitly transports low-dimensional object attributes, including position, scale, and depth, as a function of the relative camera viewpoint, while its decoder is agnostic to the target camera. Consequently, unseen viewpoints are represented through explicit transformations of the object latents within the same latent space rather than through unseen camera queries to the decoder. As further illustrated in Figure~\ref{fig:osrt_vs_port}, OSRT degrades substantially at unseen viewpoints, whereas PORT maintains stable object representations and reconstructions throughout the continuous viewpoint sweep. These results show that strong novel-view reconstruction at the training viewpoints does not by itself guarantee a persistent object representation under continuous viewpoint changes.

\subsubsection{Particle Correspondence under Viewpoint Changes}
\label{app:lpwm_no_correspondence}

In LPWM~\citep{daniel2025lpwm}, particle identity is defined by the image patch from which the particle originates rather than by a particular physical object. This induces a particle-grid regime in which each particle is associated with a local region around its originating patch, and object features can be transferred to neighboring particles when the object's image-space projection moves outside that region. Consequently, under viewpoint changes that induce large image-space displacements, the same particle index in the source and target views is not guaranteed to correspond to the same physical object.

\begin{figure*}
\includegraphics[width=\linewidth]{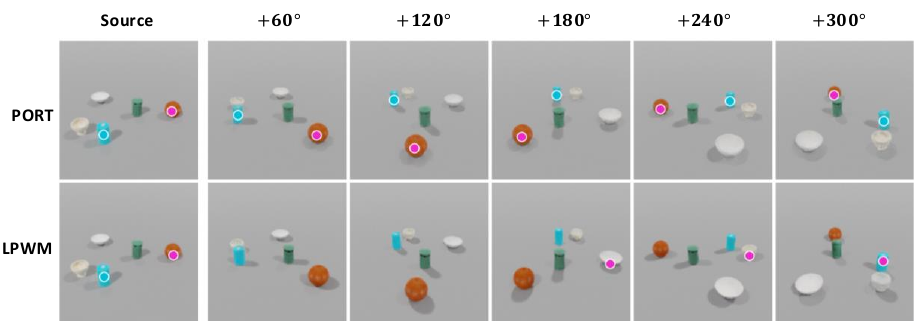}
\caption{\textbf{Particle-to-object correspondence across viewpoints.}
We visualize how the particles selected in the source view correspond to objects across target viewpoints. PORT preserves the identities of the selected source particles, such that each particle consistently tracks the same physical object across all views. In contrast, LPWM does not maintain persistent particle-to-object correspondence during viewpoint rollout, causing the assignment of a particle to change across views.}
\label{fig:identity}
\end{figure*}

\begin{figure*}
\includegraphics[width=\linewidth]{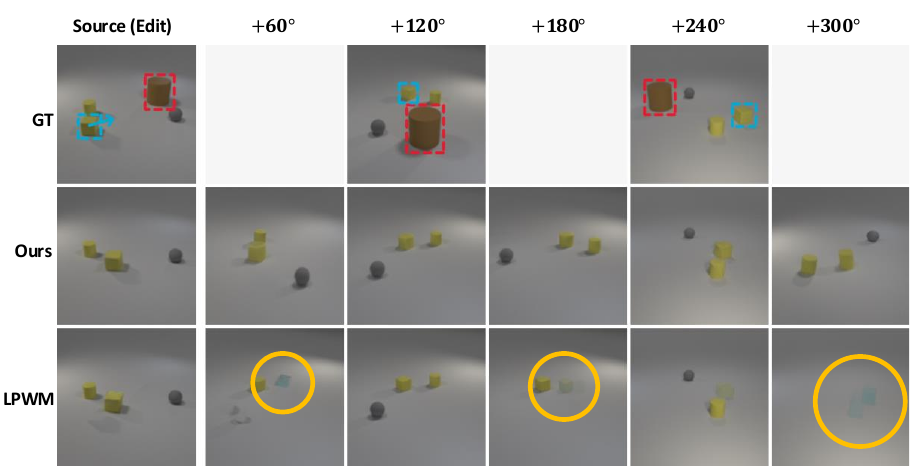}
\caption{\textbf{View-consistent object-level scene editing.}
We remove the cylinder marked by the red box and move the yellow cube marked by the blue box in the source view, and propagate the edited representation across target viewpoints. PORT consistently preserves both edits across viewpoint changes. In contrast, LPWM does not maintain persistent particle-to-object correspondence, causing edited object states to be incorrectly propagated and producing visible artifacts across views, highlighted by the yellow circles. The available ground-truth views at $+120^\circ$ and $+240^\circ$ are shown only as references to the original, unedited scene; ground truth is not available for the edited scene.}
\label{fig:lpwm_edit}
\end{figure*}

This behavior is further related to the fact that the LPWM encoder processes each frame independently and does not explicitly establish cross-view associations. LPWM also replaces explicit tracking with this grid-based representation and is primarily designed for settings with relatively small camera motion. In contrast, PORT directly transports each source particle to the target viewpoint conditioned on the relative camera pose, thereby preserving particle identity across views. Figure~\ref{fig:identity} illustrates this difference, while Figure~\ref{fig:lpwm_edit} shows how the lack of persistent correspondence can lead to incorrect state reassignment and degraded cross-view generation after object-level editing. These design choices in LPWM therefore do not enforce persistent object-level correspondence across viewpoints.

\subsection{Triangulation Details}
\label{app:triangulation}

\subsubsection{Triangulation Protocol}

In the main paper, we evaluate whether the 2D locations of the same object transported across multiple viewpoints are consistent with a single underlying 3D position. We first match particles to ground-truth objects in the source view and then transport the matched particle to each target viewpoint. The predicted 2D object center at each viewpoint is converted into a 3D camera ray using the calibrated camera parameters, and the object's 3D position is estimated by computing the least-squares intersection of the resulting rays.
On TP-OBJ3D, we use the predicted locations from all six ring views and measure the Euclidean distance between the triangulated 3D position and the ground-truth object center. All 3D errors are reported in world-coordinate units, where the object radius is $0.5$. As a sanity check, applying the same triangulation procedure to the ground-truth 2D projections yields only numerical-precision error, confirming the correctness of the camera projection and triangulation implementation.

\subsubsection{Analysis of the $z$-Axis Bias}
\label{app:z_bias}
\begin{figure*}
\includegraphics[width=\linewidth]{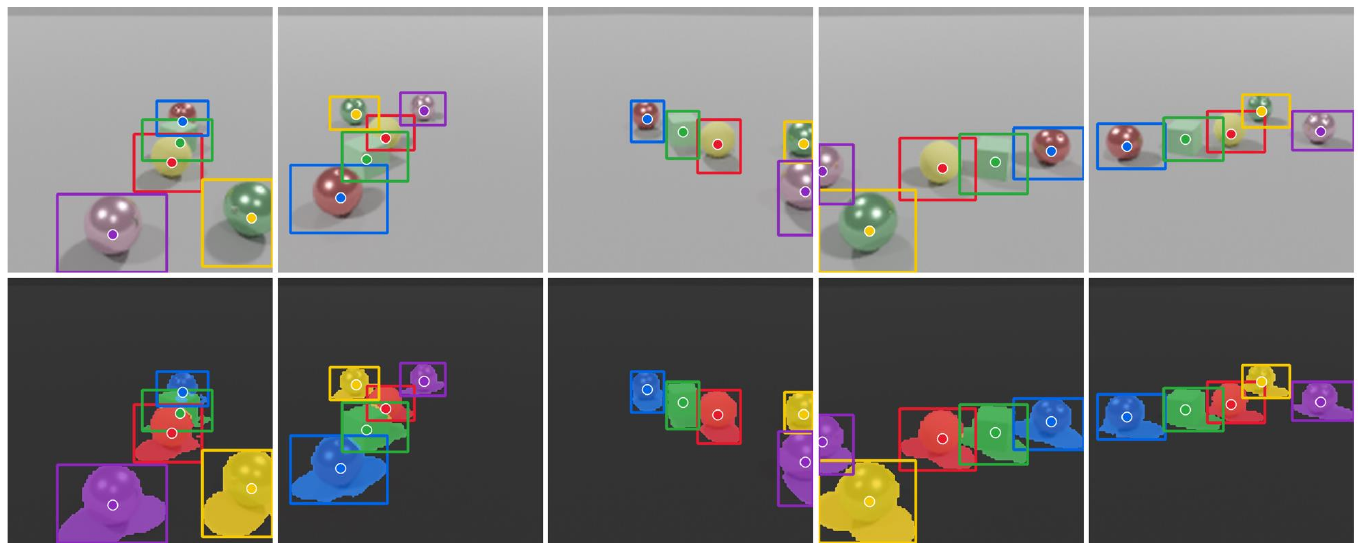}
\caption{\textbf{Particle position and scale visualization on TP-OBJ3D.} The DLP encoder occasionally assigns part of an object's cast shadow to the same particle as the object itself, causing the predicted particle center to shift downward from the true object center in the image plane.}
\label{fig:z_bias}
\end{figure*}

A substantial portion of the 3D localization error reported in the main paper arises from a systematic bias along the $z$ axis. As illustrated in Figure~\ref{fig:z_bias}, the DLP encoder occasionally captures part of an object's cast shadow as part of the particle representing that object. This causes the predicted 2D particle center to shift slightly downward from the true object center in the image plane. Because this downward localization bias is repeated across viewpoints, it results in a consistent offset along the $z$ axis in the triangulated 3D position.

\subsection{Linear Probing Details}
\label{app:linear_probing}

\subsubsection{Probing Protocol}
\label{app:linear_probing_protocol}
Following the linear-probing approach of ~\cite{daniel22adlp}, we freeze all learned representations and train only a linear regressor to predict object-level 3D position and depth. Since object ordering is not fixed in general multi-object scenes, we first match objects to representation units in the source view and independently probe each matched object representation. \rev{The transported states are predicted at five fixed relative azimuth offsets, and no camera parameters are provided to the probe.}

The train, validation, and test splits are constructed at the scene level so that different views of the same scene never appear across different splits. We evaluate 3D position in a coordinate frame aligned with the source-camera azimuth. For depth, we use the object's depth relative to the scene center as the primary target, removing the camera-to-scene-center distance from the raw camera-axis depth.

For PORT and LPWM, the source representation contains the particle position, scale, depth, presence, and appearance attributes. When cross-view information is included, we additionally use the object states predicted at other viewpoints. Patch AE does not provide explicit object-level units, so we probe the local feature centered at each object centroid together with its 2D centroid position. OSRT provides object-centric slots; we therefore evaluate both the object-aligned slot representation alone and the same slot augmented with its decoded 2D centroid, allowing us to separate the information contained in the slot latent from that provided by an explicit positional readout.

\subsubsection{Additional Linear-Probing Analysis}
\label{app:linear_prob_analysis}
%table
\begin{table}[t]
\centering
\small
\setlength{\tabcolsep}{5pt}
\begin{tabular}{lccc}
\toprule
\textbf{Probe Input}
& \textbf{Dim.}
& \textbf{TP-OBJ3D}
& \textbf{CLEVR3D} \\
\midrule
Source position only
& 2
& 0.485
& 0.446 \\

Source particle attributes
& 10
& 0.396
& 0.316 \\

Source position + transported positions
& 12
& 0.151
& 0.099 \\

\textbf{Source attributes + transported states}
& \textbf{20}
& \textbf{0.140}
& \textbf{0.066} \\
\bottomrule
\end{tabular}
\caption{
Per-object 3D-position probing with progressively richer inputs.
Most of the improvement comes from adding correspondence-preserving transported object states, while the remaining particle attributes provide a smaller additional gain.
}
\label{tab:probe_input_ablation}
\end{table}

\textbf{What contributes to 3D-position probing performance?}
To identify which components of the representation contribute to 3D-position prediction, we progressively add information to the per-object probe input while keeping the matched object population fixed. Table~\ref{tab:probe_input_ablation} summarizes the results.
Using only the source-view 2D particle position yields errors of $0.485$ and $0.446$ on TP-OBJ3D and CLEVR3D, respectively.
Adding the remaining source particle attributes---scale, depth, presence, and appearance---reduces the errors to $0.396$ and $0.316$.
The largest improvement, however, comes from adding the transported positions of the same object across viewpoints: even without the remaining particle attributes, the error drops to $0.151$ and $0.099$.
Using the full source attributes together with the transported states further reduces the error to $0.140$ and $0.066$.
These results show that most of the linearly accessible 3D-position information comes from the correspondence-preserving cross-view object states produced by transport, rather than from simply increasing the dimensionality of the source-view representation.

\textbf{Whole-scene probing.}
In addition to per-object probing, we evaluate whether a linear regressor can jointly predict the 3D positions of all objects from the complete scene representation (Table~\ref{tab:probe_whole_scene}).
For particle-based representations, particles are sorted by their predicted source-view image-space $x$-coordinate and flattened into a single vector, without using ground-truth object identities.
For OSRT, we use its full scene-level set representation for whole-scene probing, whereas the per-object results in the main paper use object-aligned slots, with and without the decoded object position.

\begin{table}[t]
\centering
\small
\setlength{\tabcolsep}{5pt}
\begin{tabular}{lccc}
\toprule
Representation
& Dim.
& TP-OBJ3D 3D $\downarrow$
& CLEVR3D 3D $\downarrow$ \\
\midrule
Patch AE
& 8,192
& 1.526
& 1.652 \\

OSRT
& 196k / 230k
& 1.934
& \textbf{1.344} \\

LPWM, source only
& 124
& 1.166
& 1.412 \\

LPWM, + camera-action rollout
& 244
& 1.166
& 1.414 \\

PORT, source only
& 124
& 1.173
& 1.389 \\

\textbf{PORT, + transported views}
& 244
& \textbf{1.119}
& 1.360 \\
\bottomrule
\end{tabular}
\caption{
Whole-scene 3D-position probing.
Particle representations are sorted by their predicted image-space $x$ coordinate before flattening to provide an observable ordering.
Unlike per-object probing, this protocol additionally requires a linear map to route an unordered object representation to ordered output slots.
}
\label{tab:probe_whole_scene}
\end{table}

On TP-OBJ3D, PORT achieves an error of $1.173$ using only the source representation, which decreases to $1.119$ when transported views are included.
The error similarly decreases from $1.389$ to $1.360$ on CLEVR3D.
In contrast, adding the camera-conditioned rollout to LPWM produces almost no change on either dataset.
On CLEVR3D, OSRT achieves the lowest whole-scene error of $1.344$.

Unlike per-object probing, whole-scene probing requires the linear regressor not only to extract 3D information from the representation, but also to resolve the correspondence between input particles and ordered output object slots.
As a result, the protocol is sensitive to particle ordering and generally yields higher error than per-object probing.
Consistent with this interpretation, sorting particles by their source-view image-space $x$-coordinate substantially improves performance compared with using the original particle ordering.
Thus, whole-scene probing reflects not only representation quality but also the consistency of particle ordering.

\subsubsection{Comparison with LPWM Rollouts}
\label{app:linear_probing_lpwm}
To isolate the effect of transported cross-view states, we compare PORT with LPWM, which uses the same particle-based representation family.
Unlike PORT, LPWM does not directly move a persistent object particle across viewpoints.
Instead, each particle remains anchored to a local patch or spatial carrier, and its next state is predicted conditioned on the camera transformation.
As the viewpoint changes, information about the same physical object may therefore be transferred to a different particle, and a particle index is not explicitly constrained to represent the same object across views.
LPWM can still generate the target-view reconstruction, but its rollout does not guarantee persistent cross-view object correspondence.

Using only the source-view representation, PORT and LPWM achieve comparable 3D-position probing performance.
However, their behavior differs substantially when predicted multi-view states are added.
For PORT, the error decreases from $0.396$ to $0.140$ on TP-OBJ3D and from $0.316$ to $0.066$ on CLEVR3D.
In contrast, LPWM changes only from $0.462$ to $0.455$ and from $0.324$ to $0.320$, respectively.
These results suggest that simply adding predicted states from multiple viewpoints is not sufficient.
Instead, correspondence-preserving cross-view object states are important for making 3D position linearly accessible.

\subsection{Manipulation Details}
\label{app:manipulation}
\paragraph{Task.}
We use the PandaPush task from EC-Diffuser~\cite{qi2025ecdiffuser}, a goal-conditioned multi-object manipulation environment simulated in IsaacGym. A Franka Panda robot is required to push three colored cubes to their corresponding target locations specified by a goal image. The goal is provided as an RGB image showing the cubes at their target positions with the robot arm retracted from view, rather than as explicit coordinates. At each control step, the policy predicts a three-dimensional end-effector displacement, and each episode lasts for 100 steps. An episode is considered successful if, at the final step, all cubes lie within $4$\,cm of their respective target positions.

\paragraph{Camera and Observation Setup.}
The original EC-Diffuser setup uses front and side cameras placed at different positions and heights. Since PORT models viewpoint changes through relative camera azimuth, we instead use a ring-camera configuration in which all cameras share the same height and radius and differ only in azimuth. We use three views: a front view, a side view, and an intermediate view between them. Each observation and goal image is encoded with the same frozen DLP encoder, and the resulting real-view or PORT-transported particles are used as policy inputs.

\paragraph{Baselines and Policy Inputs.}
We use EC-Diffuser~\citep{qi2025ecdiffuser} as our main baseline. EC-Diffuser converts the RGB observation and goal image into object-centric particle sets using a frozen DLP encoder, and feeds these particles to an entity-centric diffusion policy. Each particle represents object-level state variables such as position, scale, depth, and appearance, and the policy predicts manipulation actions conditioned on the particle representations of the current observation and the goal. In the standard multi-view PandaPush setting, EC-Diffuser independently encodes two real camera images from the front and side views. Because the two views are encoded independently, particle indices are not explicitly aligned across views, and the two particle sets are provided to the policy as separate entities together with view information. The \textbf{2R} setting in Table~\ref{tab:manipulation} corresponds to this two-real-view EC-Diffuser baseline.

For the PORT-based inputs, we use only a single real camera observation. In Table~\ref{tab:manipulation}, $R$ denotes particles obtained by encoding a real image with the DLP encoder, while $T$ denotes particles obtained by transporting the source particles to a target viewpoint using PORT. In \textbf{1R+1T}, the real side-view particles are combined with particles transported to the front viewpoint, while \textbf{1R+2T} additionally includes particles transported to the intermediate viewpoint. Because PORT preserves particle indices during transport, the same particle index across viewpoints corresponds to the same source object representation. We therefore concatenate the features of same-index particles across views to form a single object token, which is then provided to the same entity-centric policy. The goal image is processed using the same encoding and transport procedure as the observation.

In the 1R + random T control, we replace the transported particle block with
the same number of particles drawn independently from the DLP latent prior
for each attribute, resampled for every timestep observation and every goal
observation, at both training and evaluation time. This control holds the
number and layout of input particles fixed while removing the information
provided by learned transport.

\paragraph{Training and Evaluation Protocol.}
We first train PORT on the multi-view observations from PandaPush and then use the trained PORT together with the frozen DLP encoder to construct the policy inputs. For all comparison settings, we use the same EC-Diffuser policy architecture and training setup, while keeping both the DLP encoder and PORT frozen during policy training. All settings are trained using the same five random seeds to ensure a consistent comparison. Evaluation is performed in closed loop for 100-step episodes. An episode is considered successful if, at the final step, all cubes are within $4$\,cm of their corresponding target positions. We report the mean and standard deviation of the success rate over the five seeds.

\paragraph{Representation-Construction Cost.}
To compare the computational cost of using additional real views with transporting particles, we measure the time required to construct the representations used as policy inputs. For a real view, we measure the time required to encode an RGB image into particle representations using the frozen DLP encoder. For a transported view, we measure the PORT forward pass that transforms the source particles to a target viewpoint. All timings are measured under the same hardware and inference setting, excluding camera capture and policy inference. Since the cost of PORT transport is substantially smaller than that of DLP encoding, additional viewpoints can be constructed with little extra computation by transporting source particles instead of encoding additional real images. The \emph{Rep. Time} reported in Table~\ref{tab:manipulation} denotes this representation-construction cost.

\subsubsection{Occlusion Analysis}
\label{app:manipulation_occlusion}

To further understand why transported representations can substitute for real
target-view observations, we analyze object localization under robot-arm
occlusion. The results are summarized in
Table~\ref{tab:occlusion_analysis}. At the front viewpoint, the real-view
representation localizes $85.6\%$ of objects, whereas the transported
representation localizes $91.8\%$. Moreover, $11.2\%$ of objects are localized
by the transported representation despite being missed by the corresponding
real-view representation. Because PORT transports representations of objects
already observed in the side-view source image rather than re-detecting them
from the target-view image, these object states can remain available to the
downstream policy under target-view occlusion.

\begin{table}[t]
\centering
\caption{Object localization under robot-arm occlusion.}
\label{tab:occlusion_analysis}
\begin{tabular}{lc}
\toprule
Metric & Localized (\%) $\uparrow$ \\
\midrule
Real-view localization & 85.6 \\
Transported-view localization & 91.8 \\
Recovered despite real-view miss & 11.2 \\
\bottomrule
\end{tabular}
\end{table}

\subsection{Gaussian Splatting from Transported Views}
\label{app:gaussian_splatting}
PORT can transport an object-centric representation from a single source observation to multiple target viewpoints. In this experiment, we investigate whether the resulting multi-view observations are sufficiently consistent to serve directly as input to an existing 3D scene representation that relies on multi-view consistency. Our goal is not to propose a new Gaussian Splatting method or to improve 3D reconstruction performance itself. Instead, we examine whether a single source observation can be expanded by PORT into multi-view RGB images and object masks that can be directly connected to an existing 3D scene modeling pipeline. This provides an additional demonstration of whether the cross-view object representations learned by PORT can support 3D scene construction beyond 2D novel-view synthesis.
\paragraph{Experimental Setup.}
For each scene, we use only a single source RGB image as input. The source image is encoded into object-centric particles using the frozen DLP encoder, and PORT transports these particles to target viewpoints covering the full $360^\circ$ camera ring. Specifically, we generate 72 viewpoints at $5^\circ$ intervals. Each transported particle set is rendered by the frozen DLP decoder into either a $128\times128$ RGB image or particle-wise alpha masks. The resulting multi-view sequence, together with the corresponding camera parameters, is used to fit a whole-scene 3D Gaussian Splatting (3DGS) representation~\citep{kerbl20233d} with the gsplat implementation~\citep{ye2025gsplat}, using its default densification schedule. Because each target viewpoint is defined directly by its relative camera motion from the source camera, the camera pose of every generated view is known by construction and does not require separate pose estimation. We apply the same procedure to TP-OBJ3D, TP-GROCERY, and real-world scenes.

\begin{figure*}
\includegraphics[width=\linewidth]{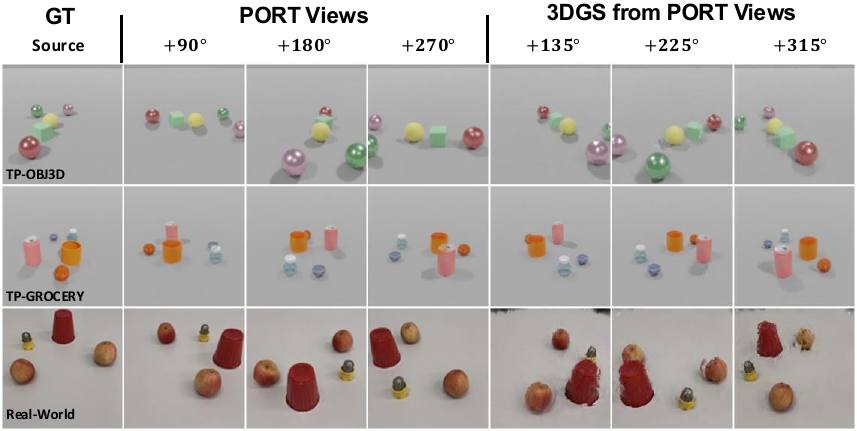}
\caption{
RGB Gaussian Splatting from PORT-generated views.
Starting from a single source image, PORT generates multi-view RGB observations that are used to fit a 3D Gaussian scene.
We show PORT views and 3DGS renderings from different viewpoints on TP-OBJ3D, TP-GROCERY, and real-world scenes.
}
\label{fig:gs_rgb}
\end{figure*}

\subsubsection{RGB Gaussian Splatting}
\label{app:gs_rgb}

Figure~\ref{fig:gs_rgb} shows RGB Gaussian Splatting results on TP-OBJ3D, TP-GROCERY, and real-world scenes. Using only multi-view images generated from a single source image, we fit a 3DGS scene and render it over a full $360^\circ$ camera trajectory.

We further evaluate this quantitatively on TP-OBJ3D and TP-GROCERY. We use 20 scenes from each dataset and keep the 3DGS configuration fixed across all settings, changing only the images used for fitting. The GT setting fits 3DGS using all available real views and evaluates it at the same camera poses. In contrast, all PORT-based settings observe only a single real source image. ``PORT direct'' evaluates the target-view images generated by PORT without 3DGS, while the remaining settings fit 3DGS using $N$, $2N$, or 72 PORT-generated views.

\begin{table*}[t]
\centering
\caption{\textbf{Quantitative evaluation of RGB Gaussian Splatting.}
Each entry reports PSNR / SSIM / LPIPS, averaged over 20 scenes. GT $N$ fits 3DGS using all available real views and evaluates it at the same camera poses. All PORT-based settings use only one real source image. ``PORT direct'' evaluates PORT-generated target views without 3DGS, while the remaining settings fit 3DGS using different numbers of PORT-generated views.}
\label{tab:gs_rgb_quant}
\small
\resizebox{\linewidth}{!}{
\begin{tabular}{lccccc}
\toprule
\textbf{Dataset}
& \textbf{GT $N$}
& \textbf{PORT direct (no 3DGS)}
& \textbf{PORT $N$ + 3DGS}
& \textbf{PORT $2N$ + 3DGS}
& \textbf{PORT 72 + 3DGS} \\
\midrule
TP-OBJ3D ($N=6$)
& 53.12 / 0.997 / 0.072
& 38.95 / 0.983 / 0.029
& 38.88 / 0.982 / 0.083
& 38.28 / 0.979 / 0.108
& 35.97 / 0.969 / 0.145 \\
TP-GROCERY ($N=12$)
& 50.90 / 0.996 / 0.082
& 30.89 / 0.934 / 0.103
& 30.93 / 0.935 / 0.162
& 30.97 / 0.935 / 0.168
& 30.99 / 0.935 / 0.172 \\
\bottomrule
\end{tabular}
}
\end{table*}

As shown in Table~\ref{tab:gs_rgb_quant}, 3DGS fitted using $N$ PORT-generated views produces PSNR and SSIM values similar to those of the target views generated directly by PORT. On TP-OBJ3D, PORT direct and the $N$-view 3DGS achieve $38.95$ dB and $38.88$ dB, respectively, while on TP-GROCERY they achieve $30.89$ dB and $30.93$ dB. These results show that multi-view observations generated from a single source image can be used to fit an existing 3DGS representation.

Increasing the number of generated views does not further improve reconstruction metrics at the real camera poses. Since all generated views are derived from the same single source observation, adding more views does not introduce additional real visual information or improve the quality of each individual target-view observation. Nevertheless, given that all PORT-based settings originate from only one real image, these results demonstrate the potential to connect PORT-generated multi-view observations to an existing 3D scene representation.
\subsubsection{Self-Supervised 3D Object Masks.}
\label{app:gs_mask}
\begin{figure*}
\includegraphics[width=\linewidth]{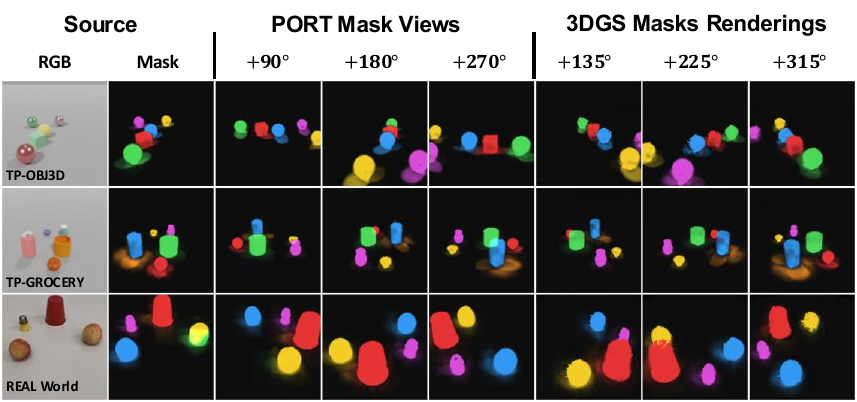}
\caption{
Self-supervised 3D object masks from PORT-generated particle masks.
The transported particle masks are used to fit a 3D Gaussian representation, enabling object-level renderings across viewpoints on TP-OBJ3D, TP-GROCERY, and real-world scenes.
}
\label{fig:gs_masks}
\end{figure*}

Because PORT uses a particle-based representation, it can generate not only RGB images but also particle mask maps at target viewpoints. Following the same procedure as RGB Gaussian Splatting, we use the multi-view particle masks generated by PORT to construct a 3D object-mask representation. Figure~\ref{fig:gs_masks} shows the resulting mask-based Gaussian representations rendered over the full $360^\circ$ viewpoint range on TP-OBJ3D, TP-GROCERY, and real-world scenes.

An important advantage of this formulation is that it does not require additional segmentation supervision. Constructing an object-aware 3D representation from conventional multi-view RGB observations typically requires object segmentations to be obtained separately for each viewpoint. In contrast, PORT obtains object masks directly from its self-supervised particle decomposition and transports them across viewpoints. This allows multi-view object masks to be generated from a single source observation without ground-truth mask annotations or an external segmentation model, and subsequently extended into an object-level 3D representation.

\begin{figure*}
\includegraphics[width=\linewidth]{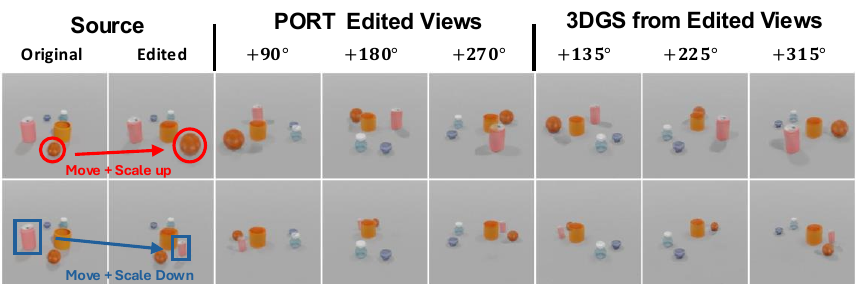}
\caption{
Object-level editing with transported views and Gaussian Splatting.
We modify the position and scale of selected objects in the source representation, transport the edited representation across viewpoints, and fit a 3D Gaussian scene from the resulting views.
}
\label{fig:gs_editing}
\end{figure*}

\subsubsection{Object-Level Editing.}
\label{app:gs_edit}
PORT's particle-based representation allows individual objects to be directly edited in the source view and the resulting edits to be transported consistently across target viewpoints. Figure~\ref{fig:gs_editing} shows examples in which a selected object is removed or moved, after which the
edited particle representation is transported to multiple viewpoints. We further use these transported views to construct a 3D Gaussian scene, demonstrating that source-level edits are reflected consistently not only across the generated multi-view observations but also in the resulting 3D
representation.

\subsection{Ablation Analysis}
\label{app:ablation}

\begin{table}[t]
\centering
\caption{\textbf{Ablation of scene-context usage on TP-OBJ3D.}
We compare the reference PORT model with a variant without inter-particle scene context and a variant that additionally routes scene context to the appearance head.}
\label{tab:ablation_context}
\small
\begin{tabular}{lccc}
\toprule
\textbf{Metric}
& \textbf{Full Context}
& \textbf{w/o Scene Context}
& \textbf{+ Context to Appearance} \\
\midrule
PSNR $\uparrow$
& \textbf{37.53} & 32.05 & 36.43 \\
LPIPS $\downarrow$
& \textbf{0.023} & 0.058 & 0.029 \\
Position error (px) $\downarrow$
& \textbf{2.56} & 3.22 & 2.87 \\
3D position error $\downarrow$
& \textbf{0.163} & 0.195 & 0.174 \\
Ray-RMS $\downarrow$
& \textbf{0.032} & 0.083 & 0.036 \\
Identity accuracy $\uparrow$
& 0.998 & 0.997 & \textbf{0.999} \\
Scale error (\%) $\downarrow$
& 14.7 & 15.0 & \textbf{14.1} \\
\bottomrule
\end{tabular}
\end{table}

\subsubsection{Scene-Context Transformer}
\label{app:ablation_context}
PORT uses a scene-context transformer to model relational information among source particles before transporting their attributes. Through self-attention, each particle can incorporate information from other particles in the scene, and the resulting context is provided to the transport heads for geometric attributes such as position, scale, and depth. To evaluate the contribution of this relational context, we train a variant without scene context, preventing each particle from accessing information from other particles. The variant is trained from scratch using the same training data, objectives, and optimization recipe as the full model; the only difference is the absence of inter-particle relational context.

As shown in Table~\ref{tab:ablation_context}, removing scene context substantially degrades novel-view reconstruction and geometric localization. The 2D position error increases from $2.56$ to $3.22$ pixels, while the triangulated 3D position error increases from $0.163$ to $0.195$. The largest difference appears in ray-RMS, which measures the geometric consistency of the transported positions across views, increasing from $0.032$ to $0.083$. In contrast, identity accuracy and scale error remain nearly unchanged. These results indicate that relational scene context primarily contributes to accurate geometric localization and cross-view geometric consistency, whereas object identity is preserved by the structured per-particle transport itself.

\subsubsection{Scene Context for Appearance Transport}
\label{app:ablation_appearance_context}
PORT uses the relational context produced by the scene-context transformer to transport geometric attributes such as position, scale, and depth, but does not directly provide this context to the appearance feature transport. To analyze this design choice, we train a variant in which the same scene context is additionally provided to the appearance head. In the reference model, appearance transport is conditioned on the source appearance feature together with geometric and camera information, whereas the variant additionally receives inter-particle scene context.

As shown in Table~\ref{tab:ablation_context}, adding scene context to the appearance head does not improve reconstruction or perceptual quality. PSNR decreases from $37.53$ to $36.43$, while LPIPS increases from $0.023$ to $0.029$, and identity accuracy remains near saturation for both models. We therefore do not observe evidence that scene-level relational information provides additional benefit for appearance transport. Together with the previous ablation, this suggests that the primary contribution of scene context lies in geometric transport rather than appearance modeling.

\subsubsection{Explicit Particle Correspondence Encoding}
\label{app:ablation_particle_id}

In the downstream manipulation experiments in Section~\ref{downstream}, we concatenate the real-view and imagined-view particle representations before providing them to the policy. While this exposes the policy to object-centric observations from both viewpoints, it does not explicitly encode the cross-view particle correspondence preserved by PORT. We therefore evaluate whether explicitly providing this correspondence can further improve downstream performance.

Specifically, we assign a learnable embedding $\mathbf{e}_k$ to each particle index $k$ and add it to the corresponding particle representation. Let $\mathbf{z}_{t,v,k}$ denote the representation of particle $k$ at time $t$ and view $v$. The representation provided to the policy is
\begin{equation}
    \tilde{\mathbf{z}}_{t,v,k}
    =
    \mathbf{z}_{t,v,k} + \mathbf{e}_k .
\end{equation}
Since PORT preserves particle indices during view transport, corresponding real- and imagined-view particles receive the same embedding.

As shown in Table~\ref{tab:ablation_particle_id}, explicit particle identity encoding does not outperform simple concatenation in the current setting. PORT is designed to preserve correspondence across viewpoints, but does not yet enforce persistent particle correspondence across time. Consequently, reusing the same particle-index embedding across temporal observations and the goal can introduce incorrect identity associations, despite being valid across views. We therefore find simple concatenation to be more effective in the current formulation. Extending PORT to preserve object correspondence along the temporal dimension may make explicit identity embeddings more beneficial by allowing the policy to exploit both cross-view and temporal correspondence.

\begin{table}[t]
\centering
\caption{\textbf{Ablation of explicit particle correspondence encoding for robotic manipulation.}
Explicitly adding a shared particle-index embedding across views does not improve over simple feature concatenation in the current PORT formulation.}
\label{tab:ablation_particle_id}
\small
\begin{tabular}{lc}
\toprule
\textbf{Policy input} & \textbf{Success rate (\%) $\uparrow$} \\
\midrule
Real + imagined (concatenation) & \textbf{77.1} \\
+ Particle identity embedding   & 63.5 \\
\bottomrule
\end{tabular}
\end{table}

\subsubsection{Camera Conditioning and Training Poses Beyond Azimuth}
\label{app:camera_conditioning}

Our main experiments use relative azimuth as the sole camera input.
This controlled setting lets us test whether learning to predict how object
states change across viewpoints from a single image can yield object-centric
representations useful for 3D position reasoning under minimal camera
conditioning. To evaluate how well this approach extends to more general
camera motion, we vary both the camera conditioning and the training pose
distribution on TP-GROCERY.

We compare three camera inputs: the relative azimuth encoding used in the
main experiments, a joint encoding of relative azimuth and elevation using
the same encoding scheme for each angle, and the full relative
$\mathrm{SE}(3)$ transformation from the source to the target camera.
For the $\mathrm{SE}(3)$ input, we concatenate the 6D rotation
representation~\citep{Zhou_2019_CVPR} of $R_{\mathrm{rel}}$ with the
relative translation vector divided by 10. We train two models with this
same $\mathrm{SE}(3)$ input: one on camera rings at multiple elevations and
one on free poses with varying camera distance and look-at point.
We retain the transport architecture and adjust the camera conditioning
vector and the corresponding input dimensions of the transport heads.

\begin{table}[h]
\centering
\small
\setlength{\tabcolsep}{4pt}
\resizebox{\linewidth}{!}{
\begin{tabular}{lllccccc}
\toprule
Evaluation setting & Camera input & Training poses
& Pos.\ [px] $\downarrow$ & Id.\ Acc.\ $\uparrow$ & Scale [\%] $\downarrow$
& PSNR $\uparrow$ & LPIPS $\downarrow$ \\
\midrule
\multirow{3}{*}{Within-ring azimuth}
& Relative azimuth & Within-ring pairs$^\star$ & 3.46 & 0.997 & 12.1 & 30.26 & 0.083 \\
& Azimuth + elevation & Multi-elevation rings$^\star$ & 3.22 & 0.997 & 16.4 & 30.36 & 0.085 \\
& Relative SE(3) & Multi-elevation rings$^\star$ & 2.73 & 0.995 & 15.6 & 30.28 & 0.090 \\
\midrule
\multirow{4}{*}{Joint azimuth + elevation}
& Relative azimuth & Within-ring pairs & 11.74 & 0.918 & 23.6 & 22.69 & 0.262 \\
& Azimuth + elevation & Multi-elevation rings$^\star$ & 3.62 & 0.990 & 23.4 & 30.18 & 0.081 \\
& Relative SE(3) & Multi-elevation rings$^\star$ & 3.16 & 0.983 & 20.1 & 29.82 & 0.088 \\
& Relative SE(3) & Free poses & 4.64 & 0.985 & 22.2 & 27.43 & 0.127 \\
\midrule
\multirow{4}{*}{Free-pose pairs}
& Relative azimuth & Within-ring pairs & 19.30 & 0.871 & 29.9 & 22.31 & 0.311 \\
& Azimuth + elevation & Multi-elevation rings & 16.42 & 0.899 & 28.0 & 22.86 & 0.275 \\
& Relative SE(3) & Multi-elevation rings & 14.15 & 0.911 & 25.7 & 23.05 & 0.261 \\
& Relative SE(3) & Free poses$^\star$ & 5.74 & 0.982 & 20.6 & 27.09 & 0.137 \\
\bottomrule
\end{tabular}
}
\caption{Camera conditioning and training-pose extensions on TP-GROCERY.
\emph{Within-ring pairs} share the same elevation and camera distance within
each scene. \emph{Multi-elevation rings} also include pairs drawn from rings
at different elevations. \emph{Free poses} vary in camera distance and
look-at point. $^\star$ indicates that the evaluation setting is covered by
the corresponding model's training pose distribution.}
\label{tab:camera_conditioning}
\end{table}

As shown in Table~\ref{tab:camera_conditioning}, the azimuth-only model's
position error increases from 3.46~px within a ring to 11.74~px when both
azimuth and elevation change. Training on multi-elevation rings and
conditioning on relative azimuth and elevation reduces the cross-ring
position error to 3.62~px, with an identity accuracy of 0.990. Under the
same training pose distribution, using full relative $\mathrm{SE}(3)$
reduces position error to 3.16~px and scale error from 23.4\% to 20.1\%,
with slightly lower identity accuracy and reconstruction quality.
The $\mathrm{SE}(3)$ model also achieves a lower position error than the
azimuth-only model in the original within-ring evaluation
(2.73 vs.\ 3.46~px).

On free-pose pairs, the $\mathrm{SE}(3)$ model trained on free poses
achieves a position error of 5.74~px and an identity accuracy of 0.982.
With the same camera input, the model trained on multi-elevation rings
has a position error of 14.15~px on those pairs. The free-pose model also
achieves a position error of 4.64~px and an identity accuracy of 0.985
in the cross-ring evaluation, which falls outside its training pose
distribution. These results show that, with suitable camera inputs and
training poses, PORT can transport object latents across changes in
elevation, camera distance, and look-at point. Reconstruction quality
remains lower in the free-pose evaluation than in the matched ring
evaluations.

\subsection{Qualitative Results}
\label{app:qualitative}
We provide qualitative results of PORT. We first present novel view synthesis and latent particle decomposition results, illustrating how object-centric representations from the source view are transported and reconstructed at target viewpoints. We also visualize manipulation rollouts on PandaPush, where PORT-generated imagined-view latent particles are used as policy observations, demonstrating how the transported representations can support downstream policy learning. We further demonstrate the controllability and interpretability of the latent particles through object-level scene editing, where the edited scene remains consistent across viewpoint changes. Finally, we present representative failure cases and discuss the current limitations of PORT. Video versions of these results, including continuous $360^\circ$ transport, manipulation rollouts, and Gaussian Splatting renderings, are available on our project website (\url{https://baekseunghyup.github.io/PORT-website/}).

\subsubsection{Novel View Synthesis and Latent Particle Decomposition}
\label{app:qualitative_nvs}

\begin{figure*}
\includegraphics[width=\linewidth]{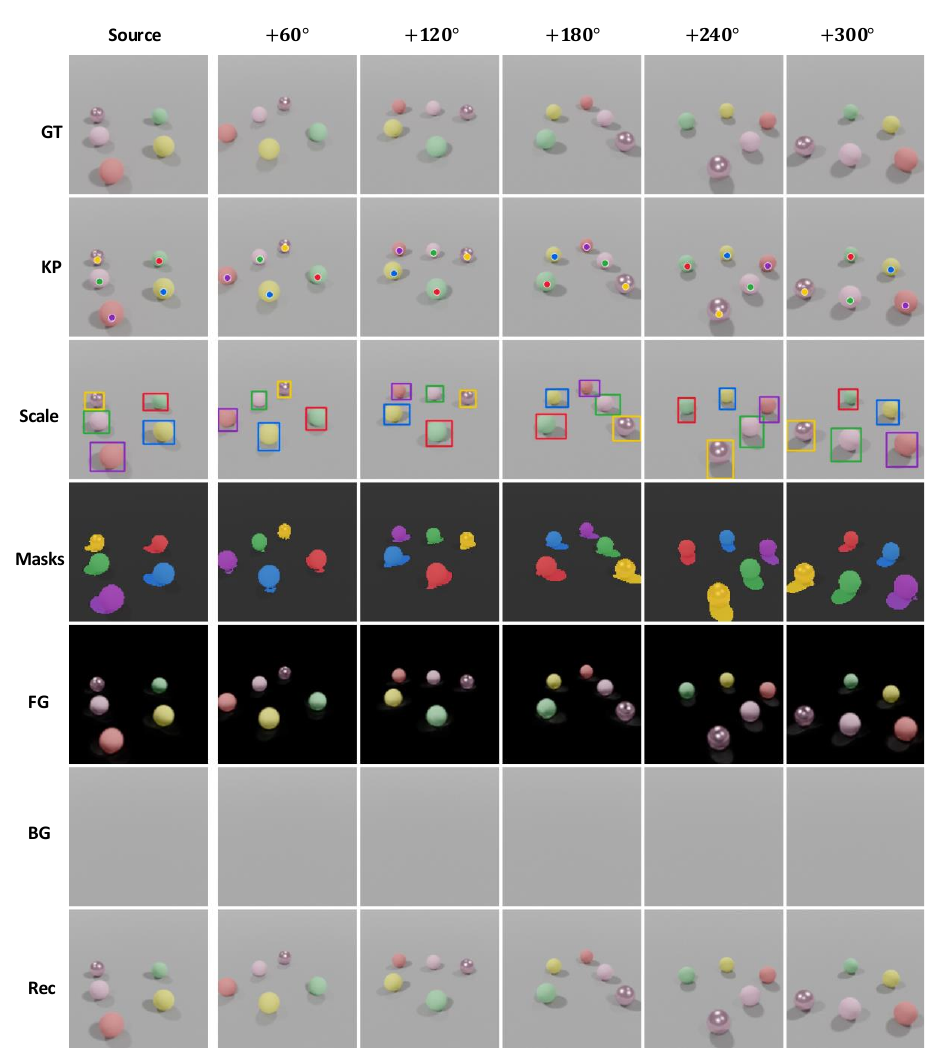}
\caption{\textbf{Qualitative results on TP-OBJ3D.}
GT: ground-truth image; KP: particle keypoints; Scale: particle scales; Masks: per-particle masks; FG: foreground; BG: background; Rec: reconstruction.}
\label{fig:tpobj3d}
\end{figure*}

\begin{figure*}
\includegraphics[width=\linewidth]{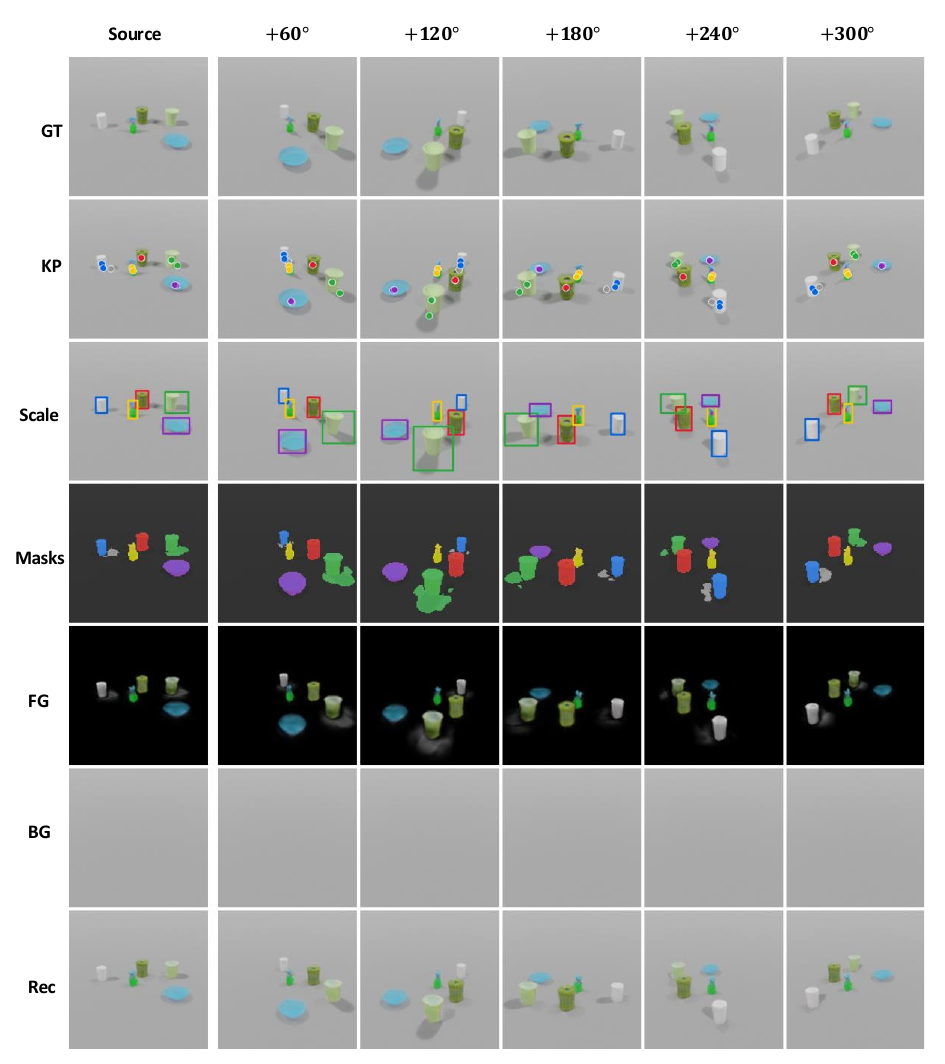}
\caption{\textbf{Qualitative results on TP-GROCERY.}
GT: ground-truth image; KP: particle keypoints; Scale: particle scales; Masks: per-particle masks; FG: foreground; BG: background; Rec: reconstruction.}
\label{fig:grocery}
\end{figure*}

\begin{figure*}
\includegraphics[width=\linewidth]{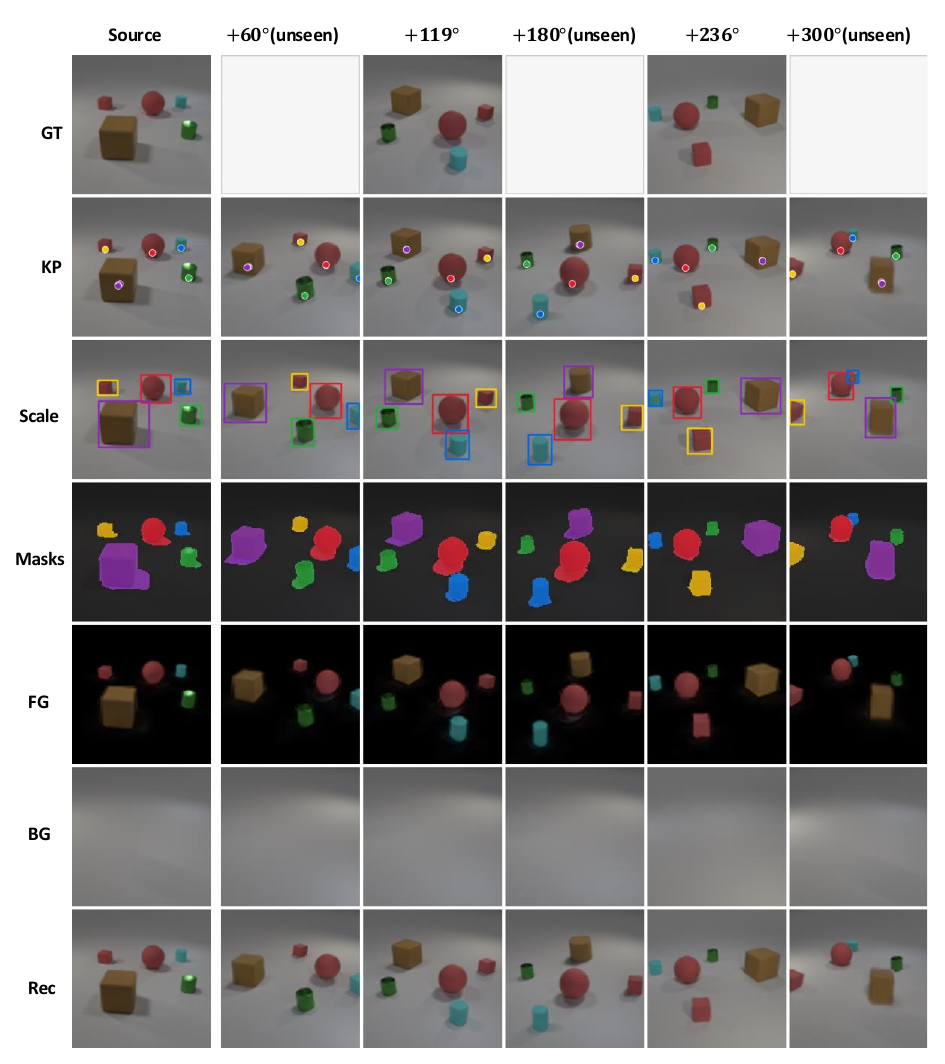}
\caption{\textbf{Qualitative results on CLEVR3D.}
GT: ground-truth image; KP: particle keypoints; Scale: particle scales; Masks: per-particle masks; FG: foreground; BG: background; Rec: reconstruction.}
\label{fig:clevr3d}
\end{figure*}

\begin{figure*}[t]
    \centering
    \includegraphics[
        width=\linewidth,
        height=0.78\textheight,
        keepaspectratio
    ]{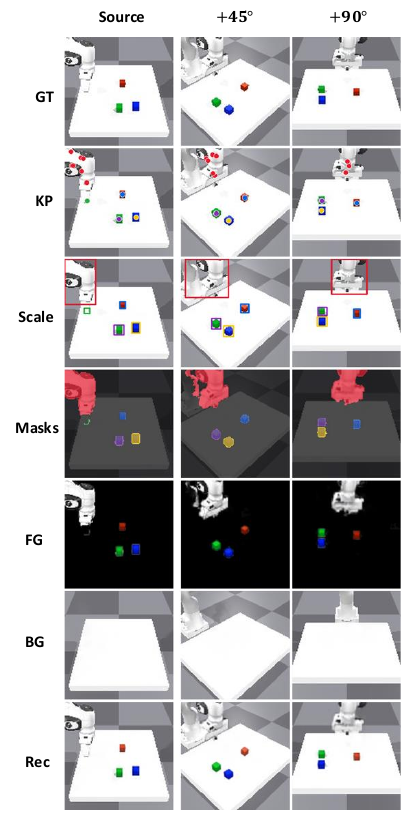}
    \caption{\textbf{Qualitative results on Panda Push.}
GT: ground-truth image; KP: particle keypoints; Scale: particle scales; Masks: per-particle masks; FG: foreground; BG: background; Rec: reconstruction.}
    \label{fig:panda}
\end{figure*}

\begin{figure*}
\includegraphics[width=\linewidth]{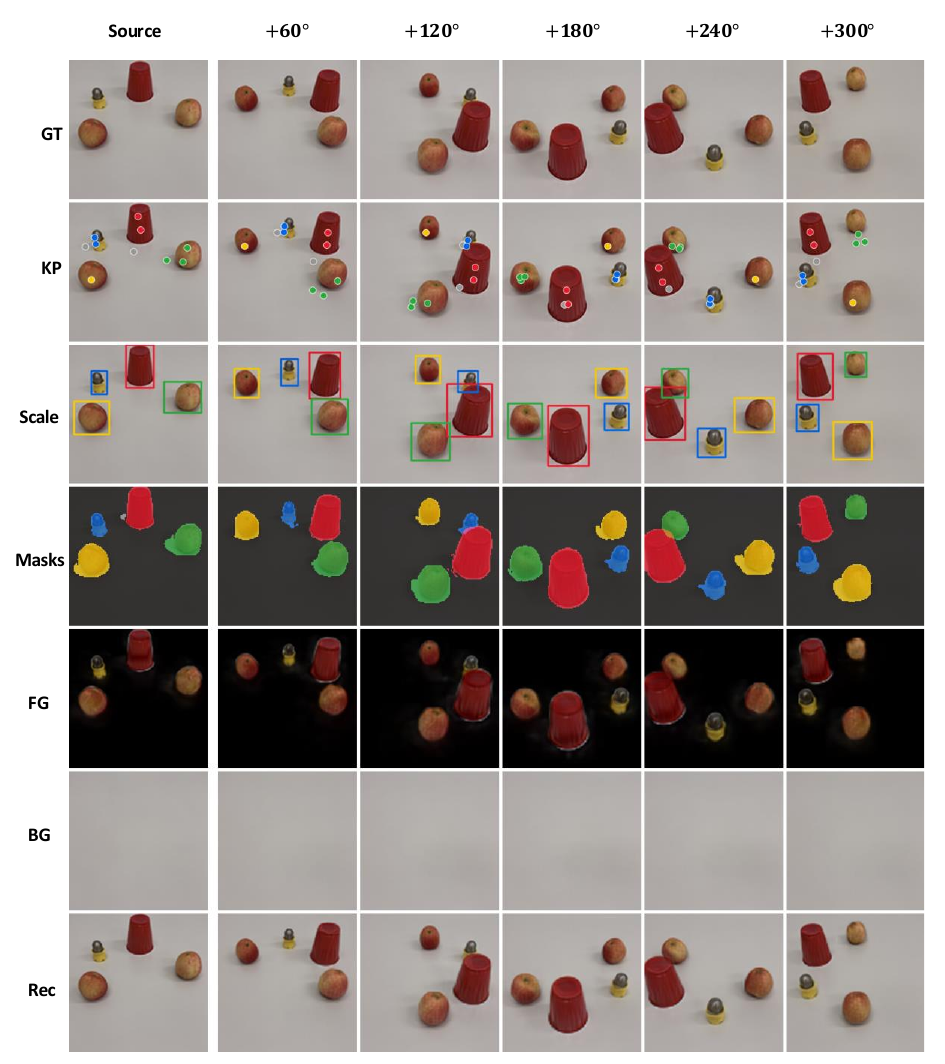}
\caption{\textbf{Qualitative results on Real-world.}
GT: ground-truth image; KP: particle keypoints; Scale: particle scales; Masks: per-particle masks; FG: foreground; BG: background; Rec: reconstruction.}
\label{fig:real}
\end{figure*}

We present novel view synthesis and latent particle decomposition results on TP-OBJ3D, CLEVR3D, TP-GROCERY, PandaPush, and real-world scenes in Figure~\ref{fig:tpobj3d}--~\ref{fig:real}. Each example shows the latent particles extracted from the source image, the particles transported to a target viewpoint, and the corresponding target-view reconstruction. These results qualitatively demonstrate that PORT maintains object-centric decomposition while producing viewpoint-dependent representations across scenes with varying complexity and domains. In addition, as shown in Figure~\ref{fig:depth_obj3d}--~\ref{fig:depth_clev}, PORT can estimate object-level depth from a single source image by triangulating object positions transported across multiple viewpoints.

\subsubsection{Object-Level Depth from a Single Image}
\label{app:qualitative_depth}

PORT can recover object-level depth from a single source image without a learned depth predictor. We first transport the active particles extracted from the source image to multiple virtual viewpoints around the source camera, obtaining multi-view 2D positions for each particle. Each predicted position is back-projected to a world-space ray using the known camera intrinsics and pose, and a 3D position is recovered for each particle through the same least-squares triangulation procedure used in our triangulation evaluation in Section~\ref{3d_geometry}.

\begin{figure*}
\includegraphics[width=\linewidth]{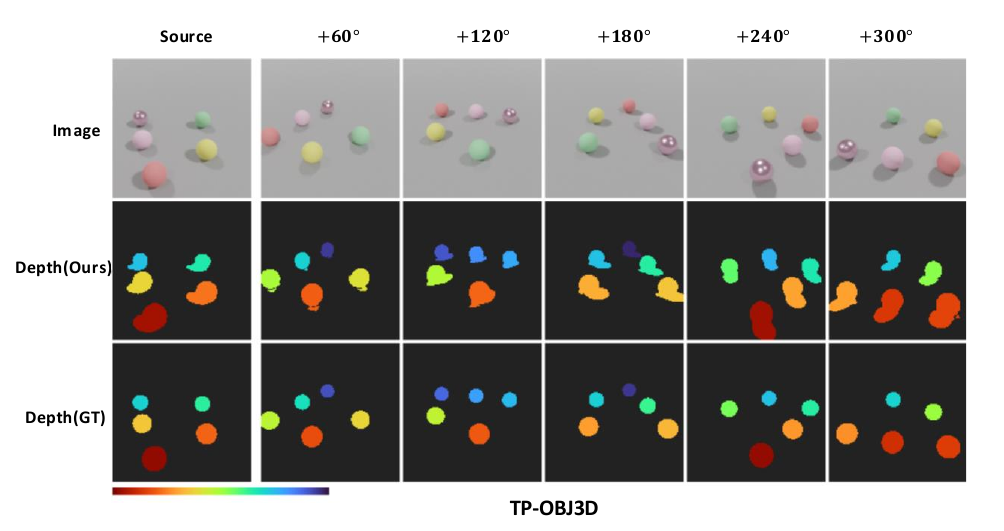}
\caption{\textbf{Object-level depth estimation on TP-OBJ3D.}
Object depth is approximated by triangulating PORT-transported object positions across multiple viewpoints.}
\label{fig:depth_obj3d}
\end{figure*}

\begin{figure*}
\includegraphics[width=\linewidth]{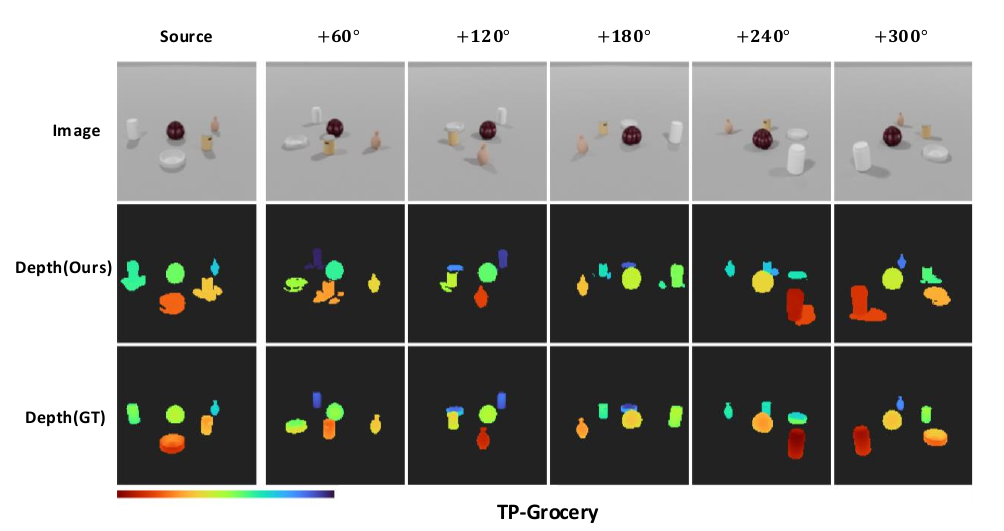}
\caption{\textbf{Object-level depth estimation on TP-Grocery.}
Object depth is approximated by triangulating PORT-transported object positions across multiple viewpoints.}
\label{fig:depth_grocery}
\end{figure*}

\begin{figure*}
\includegraphics[width=\linewidth]{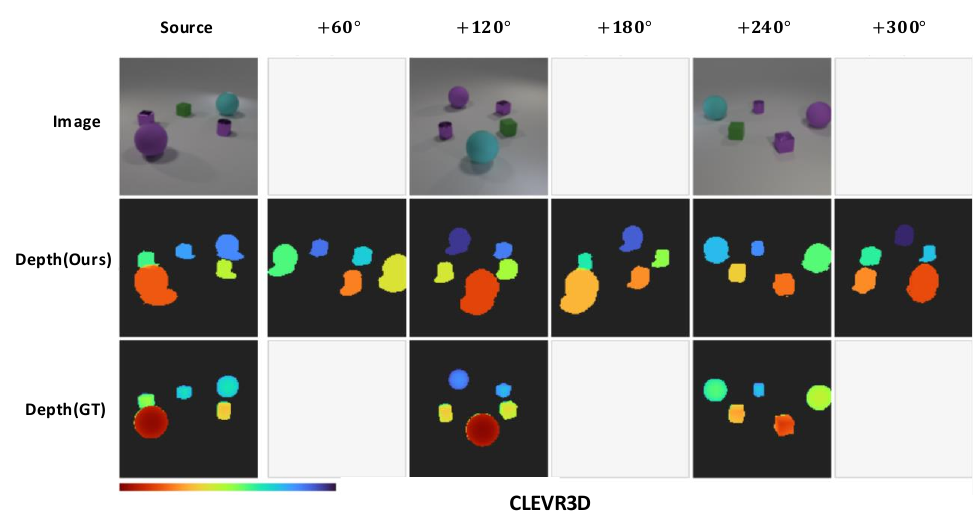}
\caption{\textbf{Object-level depth estimation on CLEVR3D.}
Object depth is approximated by triangulating PORT-transported object positions across multiple viewpoints.}
\label{fig:depth_clev}
\end{figure*}

To visualize depth, we assign the distance between each triangulated 3D position and the camera center to the decoded alpha region of the corresponding particle in the selected viewpoint. Overlapping particles are combined using an alpha-weighted average. No depth supervision, learned depth predictor, or ground-truth 3D information is used in this procedure. Figure~\ref{fig:depth_obj3d}--\ref{fig:depth_clev} shows the resulting triangulation-based depth estimates. Since PORT represents scenes using object-level particles, the resulting depth is limited to foreground objects and does not recover fine-grained intra-object surface depth or depth for the background and floor.

\subsubsection{Policy Learning with Transport Latent Particles}
\label{app:qualitative_rollout}

\begin{figure*}
\includegraphics[width=\linewidth]{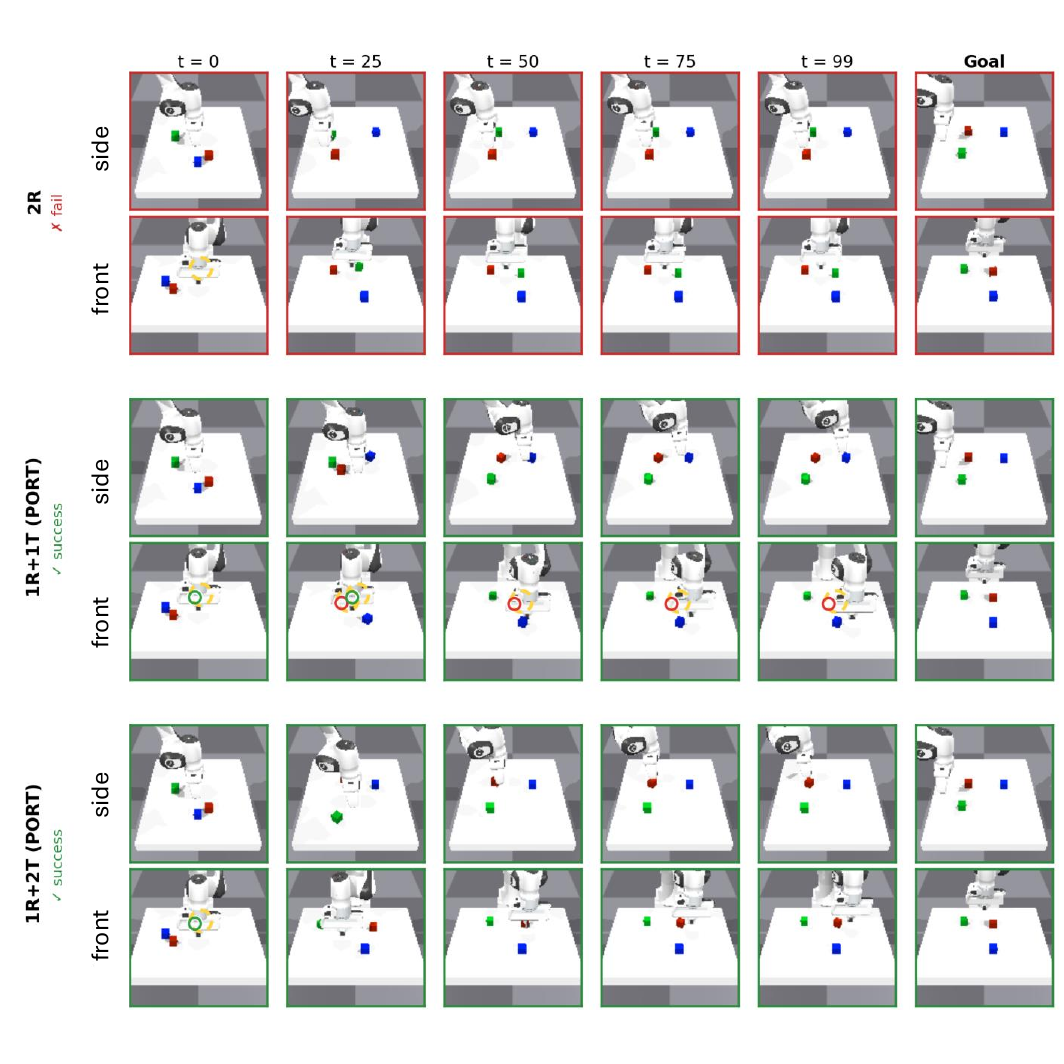}
\caption{\textbf{PandaPush policy rollout with PORT-generated imagined views.}
We show a representative manipulation rollout using transported latent particles as additional policy observations. The yellow dashed circle highlights a frame in which the cube is occluded.}
\label{fig:qual_panda1}
\end{figure*}

\begin{figure*}
\includegraphics[width=\linewidth]{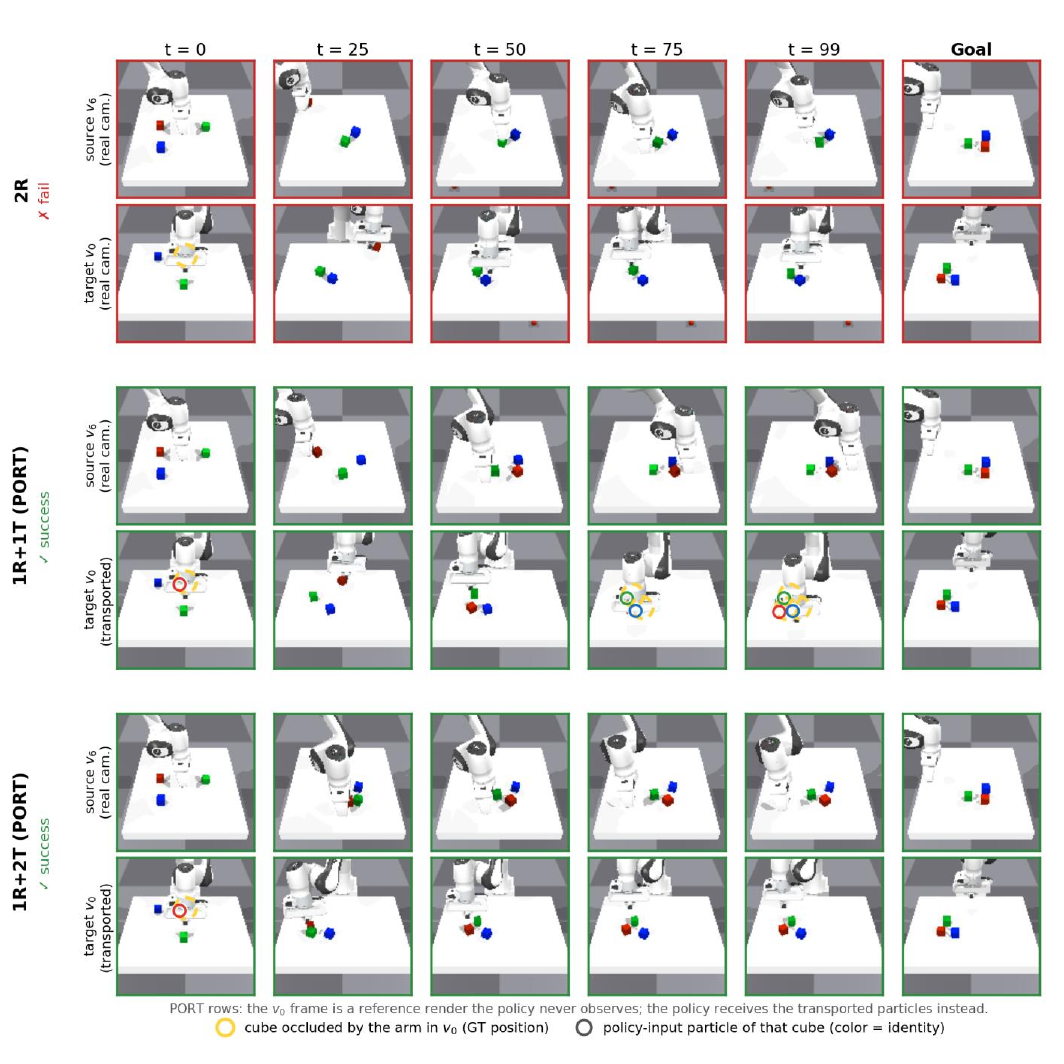}
\caption{\textbf{PandaPush policy rollout with PORT-generated imagined views (second example).}
We show a representative manipulation rollout using transported latent particles as additional policy observations. The yellow dashed circle highlights a frame in which the cube is occluded.}
\label{fig:qual_panda2}
\end{figure*}

Figure~\ref{fig:qual_panda1}--~\ref{fig:qual_panda2} shows manipulation rollouts on PandaPush in which PORT-generated imagined-view latent particles are used as policy observations. The policy receives one real-view observation together with additional-view representations transported by PORT and manipulates the objects toward their target positions. These results qualitatively demonstrate that PORT's transported object representations can serve as effective multi-view observations for downstream control, beyond their use for novel-view reconstruction.

\subsubsection{Interactive Scene Editing}
\label{app:qualitative_editing}

\begin{figure*}
\includegraphics[width=\linewidth]{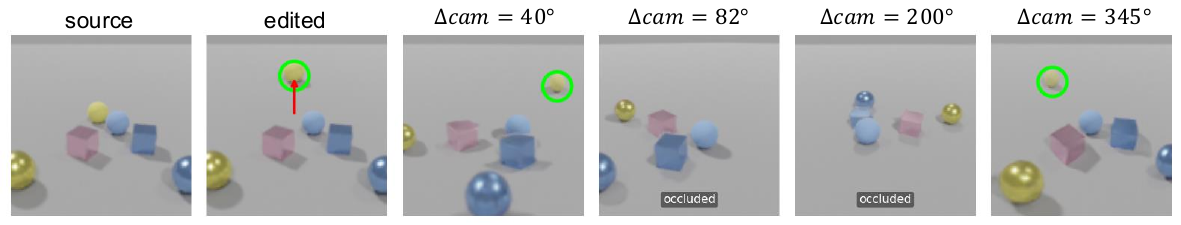}
\caption{\textbf{Object-level scene editing across viewpoints.}
We move the yellow ball upward in the source view and transport the edited particle to multiple target viewpoints. PORT consistently preserves the edited object state under viewpoint changes, including viewpoint-dependent occlusion and reappearance, even for an edited scene configuration not observed during training. This qualitatively indicates that PORT learns viewpoint-conditioned object transformations rather than memorizing fixed scene configurations.}
\label{fig:scene_editing}
\end{figure*}

PORT supports object-level scene editing through its interpretable latent particle representation while preserving the edited object state across viewpoints. As shown in Figure~\ref{fig:scene_editing}, we move the yellow ball upward in the source view and transport the edited particle to different target viewpoints. The edited object remains visible at a $40^\circ$ camera rotation, becomes occluded around $82^\circ$ and $200^\circ$, and reappears near $345^\circ$. This demonstrates that PORT remains robust to viewpoint changes even after object-level editing. Despite moving the object to a configuration not observed during training, the transported object undergoes consistent viewpoint-dependent transformations: it becomes occluded at the appropriate viewpoints and reappears as the camera continues to rotate. This behavior suggests that PORT learns how to transport object latents according to camera viewpoint, rather than memorizing fixed scene configurations.

\subsubsection{Failure Cases}
\label{app:qualitative_failure}

% Particle-based object-centric representations decompose object attributes such as position, scale, depth, transparency, appearance features, and background, allowing these factors to be interpreted and modeled separately. However, the current particle decomposition does not enforce a one-to-one correspondence between a physical object and a single particle. As shown in Figure~\ref{fig:failure_particle}, a single object can be represented by multiple particles. Since there is no explicit constraint indicating that these particles belong to the same object, their appearance features can become inconsistent during viewpoint transport, leading to incoherent target-view generation for complex objects.

\begin{figure*}
\includegraphics[width=\linewidth]{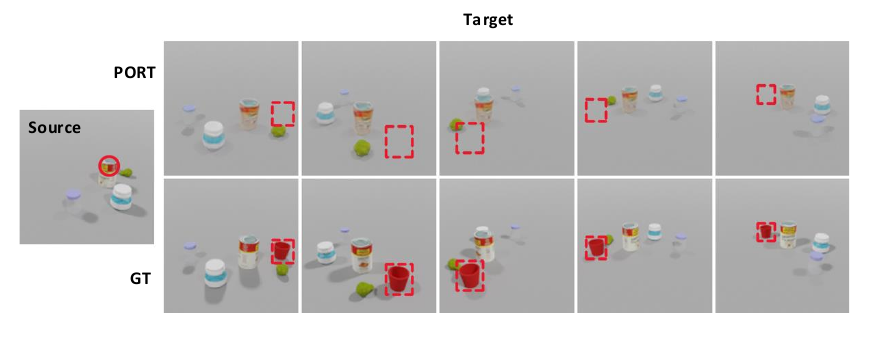}
\caption{\textbf{Failure case: objects unobserved in the source view cannot be recovered.}
PORT transports only the particles observed in the source image. As a result, objects that are completely hidden in the source view but become visible from target viewpoints are not generated. Red dashed boxes indicate the missing object in the target views.}
\label{fig:failure_occlusion}
\end{figure*}

PORT also transports only the particles observed in the source image. Therefore, as illustrated in Figure~\ref{fig:failure_occlusion}, it cannot recover objects that are completely hidden in the source view but become visible from a target viewpoint. This limitation reflects the inherent uncertainty of reasoning from a single observation. Future work could explore representations that explicitly group multiple particles belonging to the same object, together with generative mechanisms for modeling scene content that is unobserved in the source view.

\end{document}

%% file: math_commands.tex
\usepackage{amsmath,amsfonts,bm}

\def\eqref#1{equation~\ref{#1}}
\def\1{\bm{1}}

\DeclareMathAlphabet{\mathsfit}{\encodingdefault}{\sfdefault}{m}{sl}
\SetMathAlphabet{\mathsfit}{bold}{\encodingdefault}{\sfdefault}{bx}{n}